\pdfoutput=1
\documentclass[10pt,twocolumn,letterpaper]{article}
\usepackage[T1]{fontenc}

\usepackage[pagenumbers]{cvpr}

\usepackage{currfile} 

\usepackage{caption} 

\usepackage{microtype} 

\usepackage{booktabs}
\usepackage{tikz}
\usetikzlibrary{arrows.meta,backgrounds}

\usepackage{algorithm}
\usepackage{algpseudocode}

\algnewcommand{\LineComment}[1]{\State \(\triangleright\) #1}
\algnewcommand\algorithmicforeach{\textbf{for each}}
\algdef{S}[FOR]{ForEach}[1]{\algorithmicforeach\ #1\ \algorithmicdo}

\usepackage{float}

\usepackage{multicol}
\raggedcolumns 
\newif\ifsupptwocol
\newif\ifsuppcolsopen
\newcommand{\suppopencols}{\ifsupptwocol\ifsuppcolsopen\else\begin{multicols}{2}\global\suppcolsopentrue\fi\fi}
\newcommand{\suppclosecols}{\ifsupptwocol\ifsuppcolsopen\end{multicols}\global\suppcolsopenfalse\fi\fi}

\AtEndPreamble{%
  \crefname{appendix}{Sec.}{Secs.}\Crefname{appendix}{Section}{Sections}%
  \crefname{subappendix}{Sec.}{Secs.}\Crefname{subappendix}{Section}{Sections}}

\newcommand{\startsupplementary}{%
  \clearpage
  \appendix
  \setcounter{figure}{0}\setcounter{table}{0}\setcounter{equation}{0}%
  \renewcommand{\thefigure}{S\arabic{figure}}\renewcommand{\theHfigure}{S\arabic{figure}}%
  \renewcommand{\thetable}{S\arabic{table}}\renewcommand{\theHtable}{S\arabic{table}}%
  \renewcommand{\theequation}{S\arabic{equation}}\renewcommand{\theHequation}{S\arabic{equation}}%
  \onecolumn
  \raggedbottom
  \supptwocoltrue
  \let\suppsection\section
  \renewcommand{\section}{\suppopencols\suppsection}%
  \begin{center}
    \Large\textbf{\thetitle}\\
    \vspace{0.5em}Supplementary Material\\
    \vspace{1.0em}
  \end{center}}

\makeatletter
\def\arxiv@alias#1#2{\@namedef{arxiv@alias@#1}{#2}}
\arxiv@alias{DBLP:conf/iccv/ZhangLLL25}{zhang2025stablecodec}
\arxiv@alias{DBLP:conf/iclr/BalleMSHJ18}{balle2018variational}
\arxiv@alias{DBLP:conf/iclr/VonderfechtL25}{vonderfecht2025lossy}
\arxiv@alias{DBLP:journals/tcsv/LiZWGM25}{li2025rdeic}
\arxiv@alias{Zhang_2018}{zhang2018unreasonable}
\arxiv@alias{theis2022lossycompressiongaussiandiffusion}{theis2022lossy}
\def\arxiv@mapkeys#1{\def\arxiv@keys{}\@for\arxiv@k:=#1\do{%
  \edef\arxiv@k{\expandafter\@firstofone\arxiv@k\@empty}% leading space after a comma
  \@ifundefined{arxiv@alias@\arxiv@k}{}{\edef\arxiv@k{\csname arxiv@alias@\arxiv@k\endcsname}}%
  \edef\arxiv@keys{\ifx\arxiv@keys\@empty\else\arxiv@keys,\fi\arxiv@k}}}
\newcommand{\arxivmapcite}{\let\arxiv@origcite\cite
  \renewcommand{\cite}[1]{\arxiv@mapkeys{##1}\expandafter\arxiv@origcite\expandafter{\arxiv@keys}}}
\makeatother

\definecolor{cvprblue}{rgb}{0.21,0.49,0.74}
\usepackage[pagebackref,breaklinks,colorlinks,allcolors=cvprblue]{hyperref}

\title{Plug-and-Compress with Frozen-model Inversion via per-eXAmple overfitted Token Embeddings}

\author{Leonardo Magliolo$^{1}$, Gabriele Spadaro$^{2}$, Giuseppe Valenzise$^{3}$, and Enzo Tartaglione$^{1,4}$\\[0.8em]
\normalsize $^{1}$ LTCI, T\'el\'ecom Paris, Institut Polytechnique de Paris, France\\
\normalsize $^{2}$ University of Turin, Italy\\
\normalsize $^{3}$ Universit\'e Paris-Saclay, CNRS, CentraleSup\'elec, L2S, France\\
\normalsize $^{4}$ CNR-ISASI, Italy\\
\normalsize\tt \{leonardo.magliolo, enzo.tartaglione\}@telecom-paris.fr\\
\normalsize\tt giuseppe.valenzise@l2s.centralesupelec.fr\\
\normalsize\tt gabriele.spadaro@unito.it
}
\begin{document}
\arxivmapcite
\twocolumn[{%
\renewcommand\twocolumn[1][]{#1}%
\maketitle
{\centering
  \captionsetup{type=figure}
  \includegraphics[width=0.88\textwidth]{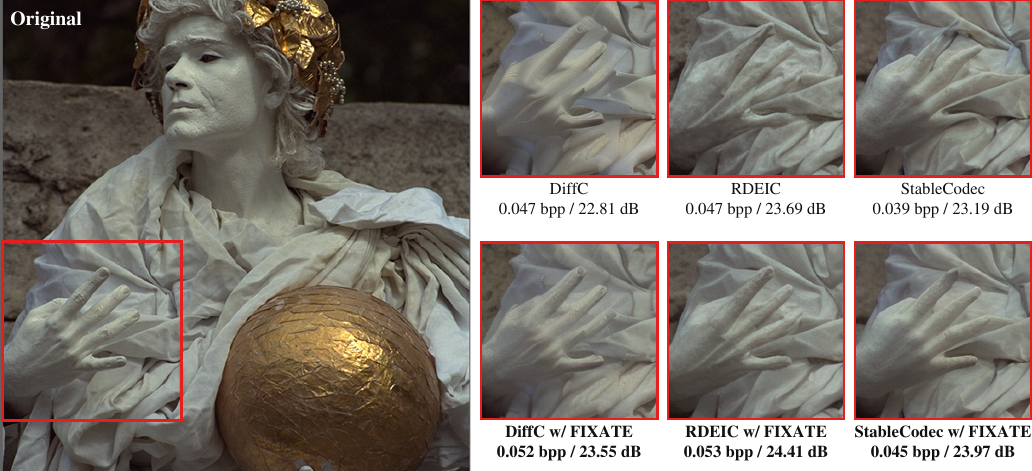}
  \captionof{figure}{Left: original Kodak image. Right, for each codec: the red-box crop decoded by the codec alone (top) and with the bits added by FIXATE (bottom).}
  \label{fig:teaser}
\par}

\vspace{1em}
}]
\begin{abstract}
Extremely low bitrate image compression increasingly relies on pretrained diffusion decoders, whose generative prior synthesizes fine-grained details the bitstream cannot afford. In diffusion-based codecs such as StableCodec, however, the conditioning is purely descriptive, fixed in advance or inferred from the input, and not fitted to the reconstruction. The prior, rather than the source, resolves the ambiguity, and the decoder generates plausible details inconsistent with the original, trading pixel-level fidelity for realism, an instance of the perception-distortion trade-off. In this work, we propose FIXATE, a plug-and-play module that makes the conditioning of a pretrained diffusion-based codec instance-specific and improves fidelity. At the encoder, a per-image conditioning vector is fitted by gradient descent through the frozen decoder under a rate-distortion objective and entropy-coded with a codec-agnostic entropy model. Since the vector acts on the denoising trajectory alone, the decoder weights and denoising steps are unchanged. At equal total bitrate, FIXATE reduces detail inconsistent with the original: with the same entropy model for all three codecs, it improves the PSNR of StableCodec, RDEIC, and DiffC on every dataset. Realism improves substantially on DiffC, is preserved on RDEIC, and decreases slightly on StableCodec.
\end{abstract}
\section{Introduction}\label{sec:intro}
Diffusion models have achieved photorealistic and controllable image synthesis, owing to their generative prior~\cite{NEURIPS2020_4c5bcfec,NEURIPS2021_49ad23d1,rombach2022high}. At extremely low bitrates (0.01 to 0.1 bpp), recent image codecs use a pretrained diffusion model as the decoder, whose prior synthesizes the fine detail missing from the bitstream~\cite{careil2024towards,Li_2025,DBLP:conf/eccv/RelicAGS24,DBLP:conf/iccv/ZhangLLL25,DBLP:journals/tcsv/LiZWGM25}. These codecs trade pixel-level fidelity for realism, as the perception-distortion trade-off predicts~\cite{Blau_2018,pmlr-v97-blau19a}. Their reconstructions contain fine detail inconsistent with the original image, as \cref{fig:teaser} shows.

Diffusion-based codecs fix the conditioning of their decoder for all images or infer it from the input~\cite{DBLP:conf/iccv/ZhangLLL25,careil2024towards,Jia_2026_CVPR}, and are trained to generalize to any natural image~\cite{ballé2017endtoendoptimizedimagecompression,DBLP:conf/iclr/BalleMSHJ18}. Because the conditioning is not fitted to the reconstruction that the decoder produces, the ambiguity left by the bitstream is resolved by the prior of the decoder rather than by the original image. Text+Sketch~\cite{lei2023textsketchimage}, Pan \etal~\cite{pan2022extremegenerativeimagecompression} and ResULIC~\cite{DBLP:conf/icml/Ke000ZG025} adapt the conditioning of the diffusion decoder to each image, and the video streaming system Promptus~\cite{DBLP:conf/aaai/WuLTHZZ26} to each frame. However, they transmit text or an embedding at a rate determined by its size. This rate is absent from their per-image optimization, and the bits of the conditioning are not traded against the distortion of the reconstruction.

To address both limitations, we propose FIXATE, a plug-and-play module that makes the conditioning of a pretrained diffusion-based codec instance-specific under a rate constraint. At the encoder, FIXATE fits a conditioning vector to each image by gradient descent through the frozen decoder, under a rate-distortion objective as in overfitted codecs~\cite{DBLP:conf/iccv/LadunePHCL23,DBLP:conf/cvpr/Kim0TSD24} and latent refinement~\cite{DBLP:conf/cvpr/CamposMDS19,NEURIPS2020_066f182b}.

The vector is coded by a compression model based on transform coding, trained in advance without any codec, so that its bits are traded against the distortion of each image. Initialized at the mode of its entropy model, the per-image optimization requires fewer steps than the 1k of ResULIC~\cite{DBLP:conf/icml/Ke000ZG025} in our experiments, the up to 10000 per frame of Promptus~\cite{DBLP:conf/aaai/WuLTHZZ26} and the up to 110000 for C3~\cite{DBLP:conf/cvpr/Kim0TSD24}. The vector is added as side information to the bitstream of the codec, whose latent, decoder weights, and number of denoising steps are unchanged. FIXATE applies to codecs whose decoder is conditioned on a sequence of embeddings.

Our contributions are as follows.

\begin{itemize}
  \item We propose FIXATE, a plug-and-play module that fits a conditioning vector of a frozen diffusion decoder to each image under a rate-distortion objective, as side information added to the bitstream of an existing codec (\cref{sec:cond,sec:vector-coding}).
  \item We introduce a compression model for the conditioning vector, based on transform coding, which provides the rate term of the per-image objective and the initialization of the vector. Its training involves no codec, and the same model is used, without retraining, with all the codecs of our experiments (\cref{sec:vector-coding}).
  \item At equal total bitrate, FIXATE improves the PSNR of StableCodec, RDEIC, and DiffC \cite{theis2022lossycompressiongaussiandiffusion,DBLP:conf/iclr/VonderfechtL25}, whose decoders perform one, two, and many denoising steps. On four datasets, the BD-PSNR~\cite{bjontegaard2001calculation} is between $0.25$ and $0.60$ dB on all 12 codec-dataset pairs of \cref{tab:bd}, and in the range $0.32$ to $1.03$ dB up to $0.03$ bpp. Realism improves on DiffC and is preserved on RDEIC. On Kodak, on the same frozen codecs, FIXATE achieves a higher PSNR than ResULIC and Promptus, and its combination with latent refinement improves it further on RDEIC and DiffC (\cref{tab:rivals,tab:variants}).
\end{itemize}

\section{Related work}\label{sec:related}

Learned codecs optimized for pixel-level fidelity produce blurry reconstructions as the bitrate decreases \cite{DBLP:conf/iclr/BalleMSHJ18,Blau_2018}, whereas generative codecs prioritize realism, first adversarial \cite{Agustsson_2019,NEURIPS2020_8a50bae2} and then diffusion-based \cite{careil2024towards,Li_2025,DBLP:conf/eccv/RelicAGS24}. The decoder of diffusion-based codecs is conditioned on a shared text prompt \cite{DBLP:conf/iccv/ZhangLLL25}, on a text inferred from the input \cite{careil2024towards} or on a representation produced by a learned image encoder \cite{Jia_2026_CVPR}. StableCodec, RDEIC and OSCAR reduce the denoising to one or two steps \cite{DBLP:conf/iccv/ZhangLLL25,DBLP:journals/tcsv/LiZWGM25,DBLP:conf/nips/GuoJCLLRLGZ25}. FIXATE is a plug-and-play module for these codecs, whose weights are unchanged.
\\
\textbf{Overfitted neural codecs.} These methods learn the parameters or latents that represent each image and code them with an entropy model or a prior. COIN and its variants overfit a neural network to a single image \cite{dupont2021coin,DBLP:journals/tmlr/DupontLAGTD22,Str_mpler_2022}. COOL-CHIC \cite{DBLP:conf/iccv/LadunePHCL23,DBLP:conf/mmsp/LeguayLPCHD23,DBLP:conf/eusipco/BlardLPCJD24} and C3 \cite{DBLP:conf/cvpr/Kim0TSD24} introduce an entropy model and latents per image, and van Rozendaal \etal~\cite{rozendaal2021overfitting} fine-tune all the weights of a learned codec. COOL-CHIC, C3, COMBINER and RECOMBINER are trained with a rate-distortion objective \cite{DBLP:conf/iccv/LadunePHCL23,DBLP:conf/cvpr/Kim0TSD24,NEURIPS2023_060b2af0,DBLP:conf/iclr/0003FGH24}. COIN, COOL-CHIC and C3 fit these variables, which form the entire representation of the image, for 50000, 40000 and up to 110000 steps. FIXATE fits only the conditioning vector of a pretrained, frozen diffusion decoder.
\\
\textbf{Learn the latents.} With the decoder frozen, Campos \etal~\cite{DBLP:conf/cvpr/CamposMDS19}, Yang \etal~\cite{NEURIPS2020_066f182b} and other content-adaptive methods \cite{DBLP:conf/cvpr/GuoWCFGB20,Lu_2020} refine the latents or encoder of a learned codec for each instance. In the rate-distortion objective of latent refinement, the rate is derived from the prior of the codec, trained on encoder outputs. FIXATE does not change the latent transmitted by the codec or its bitstream and adds, as side information, a conditioning vector whose rate is derived from an entropy model trained on optimized vectors.
\\
\textbf{Learn the conditioning.} Closest to FIXATE are methods that adapt the conditioning of a diffusion model per image, per sequence, or, in the video streaming system Promptus \cite{DBLP:conf/aaai/WuLTHZZ26}, per frame. Text+Sketch transmits an inverted text prompt \cite{lei2023textsketchimage}, Pan \etal learn a text embedding \cite{pan2022extremegenerativeimagecompression}, and ResULIC uses an optimized prompt, also as a plug-in for PerCo and Text+Sketch \cite{DBLP:conf/icml/Ke000ZG025,careil2024towards}. GFix post-processes the output of a video codec with a diffusion model and fine-tunes its text embedding and weights on each sequence, under a rate-distortion objective with a prior estimated on that sequence \cite{DBLP:conf/iscas/TengGDJZADLB26}. The other four methods transmit text, a fixed-size embedding or an embedding compressed with an existing codec, at a rate determined by its size and absent from their objective. Instead, FIXATE includes the rate of its vector in the per-image objective. Unlike textual inversion \cite{gal2023an} followed by a learned entropy model, FIXATE fits its vector on the distortion of the decoded image, and trains its entropy model on the fitted vectors through the frozen decoder.

\begin{figure*}[t]
  \centering
  \includegraphics[width=\textwidth]{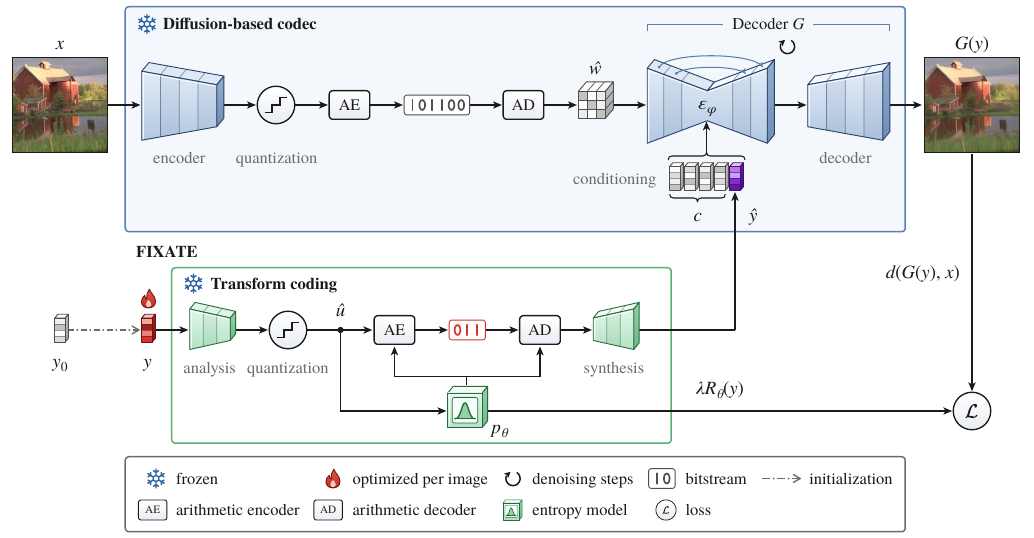}
  \caption{Per-image compression with FIXATE, once the transforms and the entropy model are trained (\cref{sec:vector-coding}). Image $x$, latent $\hat{w}$ transmitted by the codec, conditioning $c$, vector $y$, its quantized latent $\hat{u}$ and reconstruction $\hat{y}$. The frozen decoder $G$ is conditioned on $[c;\hat{y}]$ (\cref{sec:cond}). At the encoder, $y$ is optimized by gradient descent through $G$ and coded as side information by the frozen transforms and entropy model.}
  \label{fig:pipeline}
\end{figure*}

\section{Preliminaries}\label{sec:prelim}
In the forward process of diffusion models \cite{NEURIPS2020_4c5bcfec}, a Gaussian noise sample $\epsilon$ is added to a clean latent $z_0$. At timestep $t$, the noisy latent is $z_t = \sqrt{\alpha_t}\, z_0 + \sqrt{1-\alpha_t}\, \epsilon$, where $\alpha_t$ is the value of the noise schedule at $t$. A denoiser is trained to predict $\epsilon$ from $z_t$ and $t$. The denoiser in text-to-image diffusion models such as Stable Diffusion \cite{rombach2022high} is additionally conditioned on a sequence of embeddings.

Diffusion-based codecs \cite{DBLP:conf/iccv/ZhangLLL25,DBLP:journals/tcsv/LiZWGM25} are built from an encoder and a generative decoder $G$, where $G$ is such a pretrained diffusion model \cite{rombach2022high}. The encoder compresses an image $x$ into the latent $\hat{w}$ that the codec transmits in its bitstream. The conditioning $c$ of $G$ is a separate input: a sequence of embeddings on which the denoiser is conditioned, either fixed for all images or inferred from $x$, \eg, by a learned image encoder.

The denoiser $\epsilon_\phi(z_t, t, \hat{w}, c)$ of these codecs, with weights $\phi$, is also conditioned on $\hat{w}$. At each denoising step, the reverse process yields $z_{t-1}$ from $z_t$, the prediction of $\epsilon_\phi$ and a Gaussian noise sample $\xi_t$ drawn at that step,
\begin{equation}
  z_{t-1} = \mu_t\big(z_t,\, \epsilon_\phi(z_t, t, \hat{w}, c)\big) + \sigma_t\, \xi_t,
  \quad \xi_t \sim \mathcal{N}(0, I),
  \label{eq:denoise}
\end{equation}
where $\mu_t$ and $\sigma_t$ are determined by the noise schedule. After one or more denoising steps, depending on the codec, the decoder of $G$ reconstructs the image from $z_0$. Since $\epsilon_\phi$ is conditioned on $c$, each $z_{t-1}$ of \cref{eq:denoise} depends on $c$.

FIXATE compresses its conditioning vector with transform coding \cite{DBLP:conf/iclr/BalleMSHJ18}, which encodes an input into a bitstream. An analysis transform computes a latent representation of the input, quantized to $\hat{u}$ by rounding, and an entropy model $p_\theta$ approximates the distribution $p$ of $\hat{u}$. The rate of $\hat{u}$ entropy-coded with $p_\theta$ is approximately $-\log_2 p_\theta(\hat{u})$ bits. The expected rate is the cross-entropy between $p$ and $p_\theta$,
\begin{equation}
  \mathbb{E}_{\hat{u} \sim p}\big[-\log_2 p_\theta(\hat{u})\big] = H(p) + D_{\mathrm{KL}}(p \,\|\, p_\theta),
  \label{eq:code_length}
\end{equation}
where the entropy $H(p)$ and the Kullback--Leibler divergence $D_{\mathrm{KL}}$, the rate overhead caused by the mismatch between $p_\theta$ and $p$, are both in bits \cite{Cover_2005}.

\section{FIXATE}\label{sec:method}
FIXATE fits to each image a conditioning vector of the frozen decoder of a diffusion-based codec. \Cref{sec:cond} introduces the conditioning, and \Cref{sec:vector-coding} covers vector fitting and coding, along with its compression model.

\subsection{Overview}\label{sec:overview}
As illustrated in \cref{fig:pipeline}, the frozen encoder produces, from an input image $x$, the latent $\hat{w}$ transmitted by the codec in its bitstream. Given $\hat{w}$, FIXATE minimizes a rate-distortion objective over a conditioning vector $y$ by gradient descent through the frozen decoder $G$, with the rate of $y$ estimated by the entropy model $p_\theta$. The compression model of \Cref{sec:vector-coding}, based on transform coding, encodes the optimized vector into a second bitstream with an analysis transform, quantization, and $p_\theta$. The compression model is trained without any codec and frozen during encoding.

At the decoder, $\hat{w}$ and the reconstructed vector $\hat{y}$ are decoded from the two bitstreams, respectively, and $\hat{y}$ is concatenated to the conditioning $c$ of \cref{eq:denoise}. The bitstream of the vector is side information added to that of the codec.

\subsection{Conditioning the denoiser}\label{sec:cond}
The fine detail that $\hat{w}$ does not determine is synthesized by the generative prior of $G$ and is not constrained to be consistent with $x$. To increase pixel-level fidelity, FIXATE fits a vector $y$ to each image and conditions the frozen $G$ on $c$ and the reconstruction $\hat{y}$ of $y$.

The vector $\hat{y}$ has the dimension of the embeddings of $c$ and is concatenated with them into $[c;\hat{y}]$. In \cref{eq:denoise}, $[c;\hat{y}]$ replaces $c$, with the weights $\phi$ of the denoiser, the weights of the decoder, and the number of denoising steps unchanged. FIXATE applies to diffusion decoders conditioned on a sequence of embeddings, whether the sequence is fixed, inferred from $x$, or a representation of $x$ produced by a learned image encoder.

Every latent $z_{t-1}$ of \cref{eq:denoise} then depends on $\hat{y}$. With the noise $\xi_t$ generated from a shared seed, the denoising trajectory is identical at the encoder and at the decoder. As a result, $y$ is optimized at the encoder for the decoded image.

\begin{algorithm}[t]
\caption{Training the compression model.}
\label{alg:training}
\algrenewcommand\algorithmicindent{0.8em}
\begin{algorithmic}[1]
\Require Training images $\{x_n\}_{n=1}^{N}$, frozen decoder $G$, initial vector $y_{\mathrm{init}}$, iterations $T$, steps $K_y$ and $K_\theta$
\Ensure Compression model $\theta$ and shared initialization $y_0$

\Statex \textbf{Stage 1: Bootstrap from distortion-optimized vectors}
\For{$n=1,\ldots,N$}
    \State $y_n^{\mathrm D} \leftarrow y_{\mathrm{init}}$
    \State Minimize $d\bigl(G(y_n^{\mathrm D}),x_n\bigr)$ over $y_n^{\mathrm D}$ for $K_y$ steps \Comment{\eqref{eq:distortion-only-vector}}
\EndFor
\State Minimize $\sum_n \mathcal{L}_{\mathrm{pre}}(y_n^{\mathrm D};\theta)$ over $\theta$ for $K_\theta$ steps \Comment{\eqref{eq:vector-pretraining}}

\Statex \textbf{Stage 2: Decoder-aware refinement}
\For{$i=1,\ldots,T$}
    \State $\hat{u}^{\star} \leftarrow \arg\max_{\hat{u}} p_\theta(\hat{u})$ \Comment{\eqref{eq:entropy-mode}}
    \State $y_0 \leftarrow \operatorname{Synthesis}_\theta(\hat{u}^{\star})$
    \For{$n=1,\ldots,N$}
        \State $y_n \leftarrow y_0$
        \State Minimize $\mathcal{L}(y_n,x_n;\theta)$ over $y_n$ for $K_y$ steps \Comment{\eqref{eq:vector-rd}}
    \EndFor
    \State Minimize $\sum_n \mathcal{L}(y_n,x_n;\theta)$ over $\theta$ for $K_\theta$ steps \Comment{\eqref{eq:compression-update}}
\EndFor
\State $y_0 \leftarrow \operatorname{Synthesis}_\theta\bigl(\arg\max_{\hat{u}} p_\theta(\hat{u})\bigr)$ \Comment{\eqref{eq:entropy-mode}}
\State \Return $\theta,y_0$
\end{algorithmic}
\end{algorithm}

\subsection{Fitting and coding the conditioning vector}
\label{sec:vector-coding}

The conditioning vector must be transmitted as side information. Its rate must therefore be included when fitting it to an image. Estimating this rate, however, requires a compression model trained on representative conditioning vectors. This creates a circular dependency: the rate-distortion-optimal vectors depend on the compression model used to encode them, while training this model requires samples from the distribution of optimized vectors. 

We address this dependency with the two-stage procedure of Alg.~\ref{alg:training}. We first bootstrap the compression model from a bank of vectors optimized without a rate constraint, and then refine it by alternating rate-aware vector fitting and compression-model updates through the frozen decoder $G$, here Stable Diffusion \cite{rombach2022high} alone. Since no codec enters this procedure, the compression model is codec-agnostic: it is trained once and used, without retraining, with all the codecs of our experiments.
\\
\textbf{Rate-aware vector fitting.} We compress $y$ using transform coding~\cite{DBLP:conf/iclr/BalleMSHJ18}. An analysis transform maps $y$ to a latent representation $u$, which is quantized by rounding to $\hat{u}$. An entropy model $p_\theta$ estimates the probability of $\hat{u}$, and a synthesis transform reconstructs the conditioning vector $\hat{y}$. The parameters $\theta$ include those of both transforms and of the entropy model. The rate required to entropy-code $\hat{u}$ is estimated as
\begin{equation}
    R_\theta(y) = -\log_2 p_\theta(\hat{u}).
    \label{eq:vector-rate}
\end{equation}
We denote by $G(y)$ the image reconstructed from the codec latent $\hat{w}$ when the frozen diffusion decoder is conditioned on $[c;\hat{y}]$ as in Sec.~\ref{sec:cond}. During the training of the compression model (Alg.~\ref{alg:training}), $G$ is Stable Diffusion alone: a Gaussian noise sample with a fixed seed replaces $\hat{w}$, and the denoiser is conditioned on $\hat{y}$ only. Thus, although $y$ is the variable optimized at the encoder, the decoder always operates on its quantized reconstruction $\hat{y}$.

For an input image $x$, we fit $y$ by minimizing
\begin{equation}
    \mathcal{L}(y,x;\theta) = d\bigl(G(y),x\bigr) + \lambda R_\theta(y),
    \label{eq:vector-rd}
\end{equation}
where $\lambda>0$ controls the trade-off between the distortion of the reconstructed image and the number of bits used by the vector. Specifically, as a distortion term we use
\begin{equation}
    d\bigl(G(y),x\bigr) = \gamma_p \lVert G(y)-x\rVert_2^2 + \gamma_s \mathcal{L}_{\mathrm{LPIPS}}\bigl(G(y),x\bigr),
    \label{eq:vector-distortion}
\end{equation}
where $\gamma_p$ and $\gamma_s$ are hyperparameters used to balance the LPIPS score and the pixel-error.
Starting from the shared initialization $y_0$ introduced below, the encoder minimizes Eq.~\eqref{eq:vector-rd} for $K_y$ gradient steps. Gradients are propagated through the analysis and synthesis transforms, the entropy model, and every denoising step of the frozen decoder. We approximate the gradient of rounding with a straight-through estimator. Consequently, the objective is evaluated using the same quantized latent $\hat{u}$ that is entropy-coded after the last optimization step.
At encoding time, $\theta$ is frozen and only $y$ is optimized. The resulting $\hat{u}$ is entropy-coded with $p_\theta$ and transmitted alongside the original codec bitstream. At the decoder, $\hat{u}$ is decoded and mapped to $\hat{y}$ by the synthesis transform, without any per-image optimization.
\\
\textbf{Coupled training problem.} The compression model should ideally be trained on vectors obtained with its own rate estimate. For training images $\{x_n\}_{n=1}^{N}$, this gives the coupled problem
\begin{equation}
\begin{aligned}
    \min_\theta \quad & \sum_{n=1}^{N} \mathcal{L}\bigl(y_n^\star(\theta),x_n;\theta\bigr), \\
    \text{s.t.}\quad & y_n^\star(\theta) = \arg\min_y \mathcal{L}(y,x_n;\theta).
\end{aligned}
\label{eq:compression-bilevel}
\end{equation}
The inner solutions depend on $\theta$ through both the reconstructed vector $\hat{y}$ and its rate $R_\theta(y)$. Conversely, updating $\theta$ requires samples of these optimized vectors. Solving Eq.~\eqref{eq:compression-bilevel} exactly requires optimizing all $N$ vectors to convergence after every update of $\theta$. Alg.~\ref{alg:training} approximates it in two stages.
\\
\textbf{Stage 1: bootstrapping from distortion-optimized vectors.} In the first stage of Alg.~\ref{alg:training}, we construct a bank of image-specific vectors without an initial compression model. For each training image $x_n$, we temporarily condition $G$ on $y_n^{\mathrm D}$ in place of $\hat{y}$, and optimize, from an initial vector $y_{\mathrm{init}}$ common to all images,
\begin{equation}
    y_n^{\mathrm D} \approx \arg\min_y d\bigl(G(y),x_n\bigr).
    \label{eq:distortion-only-vector}
\end{equation}
The resulting vectors $\{y_n^{\mathrm D}\}_{n=1}^{N}$ form the initial training distribution. We pretrain the transforms and entropy model on this bank by minimizing
\begin{equation}
    \mathcal{L}_{\mathrm{pre}}(y_n^{\mathrm D};\theta) = \lVert \hat{y}_n-y_n^{\mathrm D}\rVert_2^2 + \lambda R_\theta(y_n^{\mathrm D}).
    \label{eq:vector-pretraining}
\end{equation}
This objective trains the compression model to reconstruct the distortion-optimized vectors at a low rate. It does not yet account for how their compression errors affect the image produced by the diffusion decoder.

The entropy model also provides the shared initialization of the vector optimizations, recomputed after every update of $\theta$. Let
\begin{equation}
    \hat{u}^{\star} = \arg\max_{\hat{u}} p_\theta(\hat{u})
    \label{eq:entropy-mode}
\end{equation}
be the mode of the entropy model. We define $y_0$ as the output of the synthesis transform for $\hat{u}^{\star}$. The optimization of each vector therefore starts from a point that is likely under $p_\theta$.
\\
\textbf{Stage 2: decoder-aware refinement.} The second stage of Alg.~\ref{alg:training} refines the compression model according to its effect on the final image reconstruction. At each of the $T$ alternating iterations, we first freeze $\theta$, initialize every $y_n$ at $y_0$, and perform $K_y$ steps minimizing the full objective in Eq.~\eqref{eq:vector-rd}. Unlike the vectors used for bootstrapping, these vectors account jointly for quantization, entropy-coded rate, and image distortion after the frozen decoder.

\begin{figure*}[t]
  \centering
  \includegraphics[width=\textwidth]{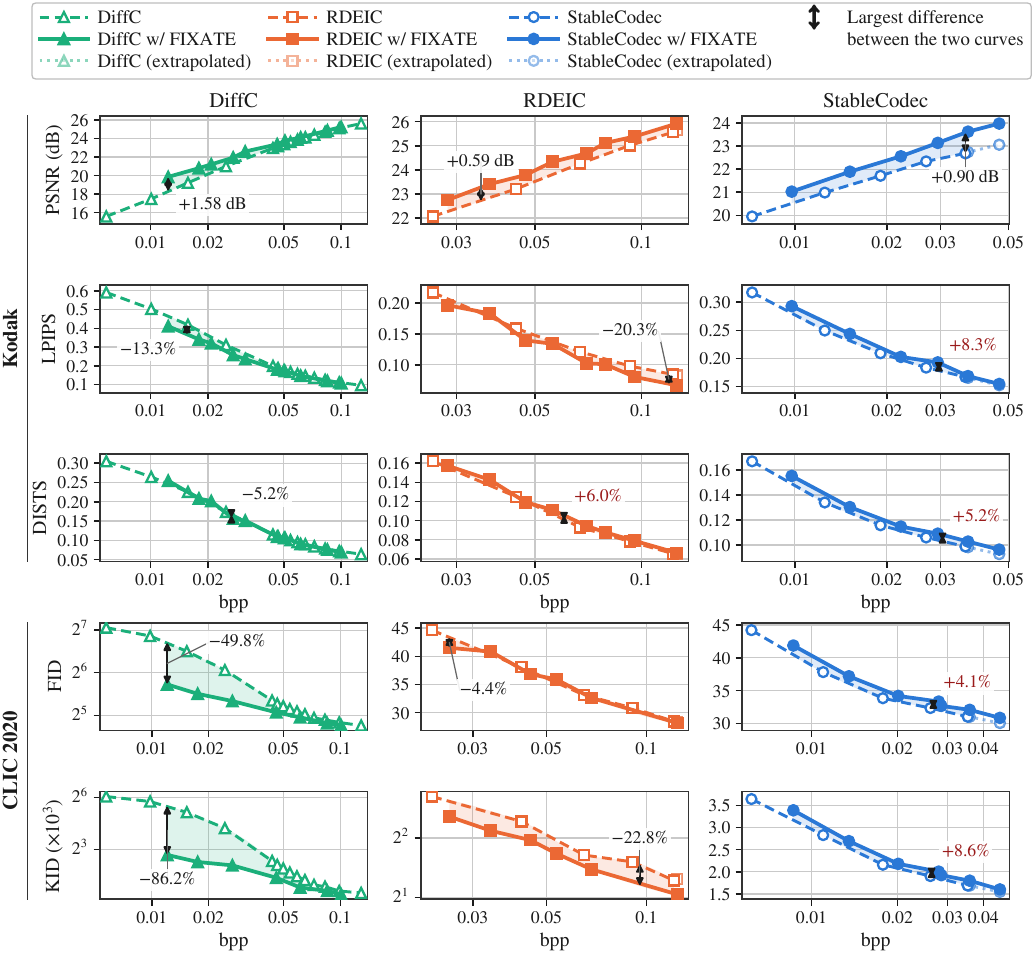}
  \caption{Rate-distortion-perception curves of DiffC, RDEIC and StableCodec with and without FIXATE on Kodak (top) and CLIC 2020 (bottom).}
  \label{fig:rd_curves}
\end{figure*}

We then hold the optimized vectors fixed and update $\theta$ for $K_\theta$ steps by minimizing
\begin{equation}
    \sum_{n=1}^{N}\mathcal{L}(y_n,x_n;\theta).
    \label{eq:compression-update}
\end{equation}
Although the weights of $G$ remain frozen, gradients are propagated through it to the transforms and the entropy model. We replace quantization with additive uniform noise during these updates, as commonly done in learned image compression~\cite{ballé2017endtoendoptimizedimagecompression}. This decoder-aware objective differs from Eq.~\eqref{eq:vector-pretraining}: it trains the compression model to preserve the information in $y$ that matters for the reconstructed image, rather than minimizing reconstruction error only in the conditioning-vector space.
At an exact solution of the inner problem in Eq.~\eqref{eq:compression-bilevel}, Danskin's theorem~\cite{Danskin_1966} allows the gradient with respect to $\theta$ to be evaluated while holding $y_n^\star(\theta)$ fixed. In practice, the vectors obtained after $K_y$ steps are approximate minimizers, and Eq.~\eqref{eq:compression-update} provides an approximate outer gradient.

\section{Experiments}\label{sec:experiments}

\begin{table*}[t]
  \centering
  \scriptsize
  \setlength{\tabcolsep}{3.5pt}
  \caption{FIXATE against each codec alone: BD-PSNR, also split at 0.03 bpp, Max.\ $\Delta$PSNR, the largest difference between the two curves, and mean relative differences at equal bpp, where negative values are better. ``--'' marks FID and KID, omitted on Kodak, and a regime without shared bitrates.}
  \label{tab:bd}
  
\begin{tabular*}{\textwidth}{@{\extracolsep{\fill}}llrrrrrrrrr@{}}
\toprule
 & & \multicolumn{5}{c}{Distortion} & \multicolumn{2}{c}{Perception} & \multicolumn{2}{c}{Realism} \\
\cmidrule(lr){3-7}\cmidrule(lr){8-9}\cmidrule(lr){10-11}
 & & \multicolumn{3}{c}{BD-PSNR (dB)$\uparrow$} & Max.\ $\Delta$PSNR & BD-MS-SSIM & LPIPS & DISTS & FID & KID \\
\cmidrule(lr){3-5}
Dataset & Codec & All & $\le$0.03 bpp & $>$0.03 bpp & (dB)$\uparrow$ & $\uparrow$ & (\%)$\downarrow$ & (\%)$\downarrow$ & (\%)$\downarrow$ & (\%)$\downarrow$ \\
\midrule
Kodak & DiffC & +0.59 & +1.01 & +0.28 & +1.58 & +0.015 & $-$9.5 & $-$0.5 & -- & -- \\
 & RDEIC & +0.44 & +0.52 & +0.44 & +0.59 & +0.000 & $-$5.9 & +2.9 & -- & -- \\
 & StableCodec & +0.60 & +0.57 & +0.80 & +0.90 & $-$0.001 & +5.3 & +4.4 & -- & -- \\
\midrule
CLIC 2020 & DiffC & +0.57 & +1.03 & +0.22 & +1.60 & +0.015 & $-$15.1 & $-$17.1 & $-$32.5 & $-$76.6 \\
 & RDEIC & +0.35 & +0.45 & +0.33 & +0.45 & $-$0.001 & $-$5.9 & +2.5 & $-$0.7 & $-$17.8 \\
 & StableCodec & +0.49 & +0.47 & +0.70 & +0.75 & $-$0.004 & +5.0 & +4.7 & +3.4 & +6.6 \\
\midrule
DIV2K & DiffC & +0.53 & +0.98 & +0.22 & +1.49 & +0.011 & $-$12.4 & $-$7.7 & $-$27.0 & $-$72.3 \\
 & RDEIC & +0.25 & -- & +0.25 & +0.31 & $-$0.004 & $-$4.6 & +0.4 & +0.8 & $-$8.0 \\
 & StableCodec & +0.35 & +0.32 & +0.46 & +0.54 & $-$0.005 & +6.3 & +4.4 & +3.6 & +7.2 \\
\midrule
Tecnick & DiffC & +0.53 & +0.87 & +0.27 & +1.17 & +0.007 & $-$9.0 & $-$4.7 & $-$14.3 & $-$56.1 \\
 & RDEIC & +0.38 & +0.34 & +0.38 & +0.46 & $-$0.001 & $-$12.4 & $-$0.1 & +2.3 & $-$1.1 \\
 & StableCodec & +0.49 & +0.45 & +0.75 & +0.80 & $-$0.005 & +3.1 & +4.5 & +3.6 & +7.7 \\
\bottomrule
\end{tabular*}

\end{table*}

\subsection{Experimental settings}\label{sec:setup}
\textbf{Implementation details.} We apply FIXATE to StableCodec \cite{DBLP:conf/iccv/ZhangLLL25}, RDEIC \cite{DBLP:journals/tcsv/LiZWGM25} and DiffC \cite{theis2022lossycompressiongaussiandiffusion,DBLP:conf/iclr/VonderfechtL25}, three diffusion-based codecs with the conditioning $c$ of \cref{eq:denoise}. StableCodec and RDEIC are used as baselines by recent diffusion-based codecs \cite{DBLP:conf/cvpr/ZhangLC26,Shi_2026_CVPR,Sheng_2026_CVPR,Jiang_2026_CVPR,Jia_2026_CVPR,Xu_2026_CVPR}. Starting from the shared $y_0$ of \cref{sec:vector-coding}, $y$ is optimized for $K_y = 700$ steps in \cref{fig:rd_curves} and \cref{tab:bd}, and $K_y = 50$ in \cref{tab:rivals,tab:variants}. Each curve with FIXATE consists of the Pareto-optimal points obtained with the same two compression models for every codec, trained with $\lambda = 0.001$ and $\lambda = 0.01$, both with $T = 4$ in Alg.~\ref{alg:training}. The weights $\gamma_p$ and $\gamma_s$ of \cref{eq:vector-distortion} and $K_\theta$ of Alg.~\ref{alg:training} are given in the supplementary material.
\\
\textbf{Datasets.} All methods are evaluated on central $512 \times 512$ crops of Kodak (24 images) \cite{kodak1993kodak}, the CLIC 2020 test set (428 images) \cite{toderici2020clic}, the DIV2K validation set (100 images) \cite{DBLP:conf/cvpr/AgustssonT17} and Tecnick (140 images) \cite{DBLP:conf/egItaly/AsuniG14}. We train the compression model on the DIV2K and CLIC 2020 training sets, Flickr2K \cite{Lim_2017}, and the first 10000 LSDIR images \cite{DBLP:conf/cvpr/LiZLCLGZTLDRTG23}.
\\
\textbf{Evaluation metrics.} The total bitrate, in bits per pixel (bpp), includes all side information. The rate of the vector is estimated with \cref{eq:vector-rate} during the optimization and measured exactly in the reported results. Distortion is measured using PSNR and MS-SSIM \cite{Wang}, perceptual quality using LPIPS \cite{Zhang_2018} and DISTS \cite{DBLP:journals/pami/DingMWS22}, and realism using FID \cite{NIPS2017_8a1d6947} and KID \cite{DBLP:conf/iclr/BinkowskiSAG18}. FID and KID are not reported on Kodak, which has too few images for their estimation \cite{DBLP:conf/cvpr/RelicAZGS25}.
\\
\textbf{Comparison methods.} We compare each codec with and without FIXATE, with the same codec weights. We calculate Bj{\o}ntegaard metrics \cite{bjontegaard2001calculation} with the codec alone as anchor, by piecewise cubic Hermite interpolation over log bpp. BD-PSNR is computed without extrapolation over the common bitrate range of both curves, and separately at or below and above 0.03 bpp (\cref{tab:bd}), since more ambiguity is left to the prior at the lowest bitrates. On Kodak, \cref{tab:rivals,tab:variants} compare FIXATE with per-image methods on the same frozen codecs and with its variants at one checkpoint per codec with bitrate in $[0.035, 0.045]$ bpp (StableCodec ft2, RDEIC $\lambda_{\mathrm{RDEIC}} = 0.1$, DiffC $T_{\mathrm{DiffC}} = 200$), since fixed quantization cannot match the bitrate of the codec alone. Other checkpoints are in the supplementary material. ResULIC \cite{DBLP:conf/icml/Ke000ZG025} and Promptus \cite{DBLP:conf/aaai/WuLTHZZ26} are evaluated with their released code and default parameters.
\\
\textbf{Per-image baselines.} ResULIC transmits its optimized prompt as text, at a rate set by the number of tokens, and Promptus, a video streaming system, transmits its fitted embedding quantized, at a rate set by rank and bit depth. We also implement latent refinement based on \cite{DBLP:conf/cvpr/CamposMDS19,NEURIPS2020_066f182b} to assess whether the conditioning channel adds information to an optimized latent. It optimizes the latent of the codec through the frozen decoder with the loss of FIXATE, with the LPIPS term included, and transmits only the codec bitstream, entropy-coded with the codec prior.

\begin{table*}[t]
  \centering
  \scriptsize
  \setlength{\tabcolsep}{1.35pt}
  \caption{Per-image optimization methods on the same frozen codecs, on Kodak, against the codec alone at the checkpoints of \cref{sec:setup}. Differences ($\Delta$) are computed at the same checkpoint, and bpp and encoding time are ratios ($\times$).}
  \label{tab:rivals}
  
\begin{tabular*}{\textwidth}{@{\extracolsep{\fill}}lc ccccc ccccc ccccc@{}}
\toprule
 & & \multicolumn{5}{c}{StableCodec} & \multicolumn{5}{c}{RDEIC} & \multicolumn{5}{c}{DiffC} \\
\cmidrule(lr){3-7}\cmidrule(lr){8-12}\cmidrule(lr){13-17}
 & & $\Delta$PSNR & $\Delta$LPIPS & $\Delta$DISTS & bpp & Time & $\Delta$PSNR & $\Delta$LPIPS & $\Delta$DISTS & bpp & Time & $\Delta$PSNR & $\Delta$LPIPS & $\Delta$DISTS & bpp & Time \\
Method & Steps & (dB)$\uparrow$ & (\%)$\downarrow$ & (\%)$\downarrow$ & $\downarrow$ & $\downarrow$ & (dB)$\uparrow$ & (\%)$\downarrow$ & (\%)$\downarrow$ & $\downarrow$ & $\downarrow$ & (dB)$\uparrow$ & (\%)$\downarrow$ & (\%)$\downarrow$ & $\downarrow$ & $\downarrow$ \\
\midrule
ResULIC~\cite{DBLP:conf/icml/Ke000ZG025} & 1000 & $-$0.05 & {\boldmath\bfseries +1.2} & {\boldmath\bfseries +2.0} & {\boldmath\bfseries $\times$1.02} & $\times$4700 & $-$0.02 & $-$0.4 & $-$2.2 & $\times$1.01 & $\times$3400 & $-$0.07 & +0.8 & +0.0 & {\boldmath\bfseries $\times$1.02} & $\times$29 \\
Promptus~\cite{DBLP:conf/aaai/WuLTHZZ26} & 10000 & $-$0.41 & +47.0 & +8.4 & $\times$1.94 & $\times$70000 & $-$0.72 & +32.6 & +10.6 & $\times$1.51 & $\times$90000 & $-$1.45 & +41.4 & +49.0 & $\times$1.78 & $\times$3200 \\
Latent refinement~\cite{DBLP:conf/cvpr/CamposMDS19,NEURIPS2020_066f182b} & 50 & +0.08 & +46.5 & +65.7 & $\times$1.20 & $\times$240 & {\boldmath\bfseries +0.63} & $-$0.8 & {\boldmath\bfseries $-$4.0} & {\boldmath\bfseries $\times$0.99} & $\times$270 & +0.30 & +30.9 & +36.0 & $\times$1.26 & $\times$60 \\
\midrule
FIXATE & 50 & {\boldmath\bfseries +0.70} & +5.3 & +4.4 & $\times$1.09 & {\boldmath\bfseries $\times$230} & +0.44 & {\boldmath\bfseries $-$5.9} & +2.9 & $\times$1.04 & {\boldmath\bfseries $\times$250} & {\boldmath\bfseries +0.59} & {\boldmath\bfseries $-$9.5} & {\boldmath\bfseries $-$0.5} & $\times$1.05 & {\boldmath\bfseries $\times$17} \\
\bottomrule
\end{tabular*}

\end{table*}

\begin{table*}[t]
  \centering
  \scriptsize
  \setlength{\tabcolsep}{1.35pt}
  \caption{Variants of FIXATE, relative to the codec alone as in \cref{tab:rivals}. Fixed quantization replaces the compression model with a uniform quantization of step 40. Pre-training only omits the fine-tuning of the compression model.}
  \label{tab:variants}
  
\begin{tabular*}{\textwidth}{@{\extracolsep{\fill}}lc ccccc ccccc ccccc@{}}
\toprule
 & & \multicolumn{5}{c}{StableCodec} & \multicolumn{5}{c}{RDEIC} & \multicolumn{5}{c}{DiffC} \\
\cmidrule(lr){3-7}\cmidrule(lr){8-12}\cmidrule(lr){13-17}
 & & $\Delta$PSNR & $\Delta$LPIPS & $\Delta$DISTS & bpp & Time & $\Delta$PSNR & $\Delta$LPIPS & $\Delta$DISTS & bpp & Time & $\Delta$PSNR & $\Delta$LPIPS & $\Delta$DISTS & bpp & Time \\
Method & Steps & (dB)$\uparrow$ & (\%)$\downarrow$ & (\%)$\downarrow$ & $\downarrow$ & $\downarrow$ & (dB)$\uparrow$ & (\%)$\downarrow$ & (\%)$\downarrow$ & $\downarrow$ & $\downarrow$ & (dB)$\uparrow$ & (\%)$\downarrow$ & (\%)$\downarrow$ & $\downarrow$ & $\downarrow$ \\
\midrule
FIXATE w/ Latent refinement & 50 & +0.29 & +35.4 & +44.9 & $\times$1.22 & $\times$270 & {\boldmath\bfseries +0.74} & $-$2.1 & {\boldmath\bfseries $-$2.6} & {\boldmath\bfseries $\times$1.02} & $\times$280 & {\boldmath\bfseries +1.20} & $-$4.6 & +3.5 & $\times$1.30 & $\times$65 \\
\begin{tabular}[t]{@{}l@{}}FIXATE, fixed quantization\\($\lambda = 0$)\end{tabular} & 50 & +0.47 & +18.3 & +29.3 & $\times$6.52 & {\boldmath\bfseries $\times$190} & +0.23 & +10.2 & +7.9 & $\times$8.53 & {\boldmath\bfseries $\times$210} & $-$0.05 & +7.8 & +29.7 & $\times$7.83 & {\boldmath\bfseries $\times$14} \\
Pre-training only & 50 & +0.19 & +8.9 & +8.9 & $\times$1.18 & $\times$230 & $-$0.11 & $-$1.3 & +10.7 & $\times$1.05 & $\times$250 & +0.42 & $-$8.2 & +1.3 & $\times$1.14 & $\times$17 \\
\midrule
FIXATE & 50 & {\boldmath\bfseries +0.70} & {\boldmath\bfseries +5.3} & {\boldmath\bfseries +4.4} & {\boldmath\bfseries $\times$1.09} & $\times$230 & +0.44 & {\boldmath\bfseries $-$5.9} & +2.9 & $\times$1.04 & $\times$250 & +0.59 & {\boldmath\bfseries $-$9.5} & {\boldmath\bfseries $-$0.5} & {\boldmath\bfseries $\times$1.05} & $\times$17 \\
\bottomrule
\end{tabular*}

\end{table*}

\subsection{Main results}\label{sec:results}
In \cref{tab:bd}, FIXATE demonstrates a PSNR improvement for every codec and dataset, with a BD-PSNR of $+0.25$ to $+0.60$ dB at equal total bitrate. MS-SSIM is higher for DiffC and changes by $0.005$ or less for StableCodec and RDEIC. The PSNR improvement means that the bits of the vector raise pixel-level fidelity more than the same bits in the codec bitstream, on one-step, two-step, and multi-step decoders.

For DiffC, the BD-PSNR in \cref{tab:bd} is $+0.87$ to $+1.03$ dB at or below 0.03 bpp and $+0.22$ to $+0.28$ dB above. On Kodak, the largest PSNR difference between the two curves of \cref{fig:rd_curves} lies below 0.04 bpp for each codec, with the PSNR curves of the other datasets in the supplementary material. For DiffC, the improvement is thus largest at low bitrates.

FIXATE achieves better perceptual quality and realism on DiffC in \cref{tab:bd} and \cref{fig:rd_curves}, with LPIPS, DISTS, FID and KID lower on every dataset where they are reported. Since trading realism for pixel-level fidelity would raise FID and KID, the reduction of FID by $14.3\%$ to $32.5\%$ at equal total bitrate reflects a more efficient use of the bits. For RDEIC, realism is preserved, with lower LPIPS and KID and with FID and DISTS between $-0.7\%$ and $+2.9\%$. On StableCodec, the four metrics rise by $3.1\%$ to $7.7\%$, an increase that the perception-distortion trade-off \cite{Blau_2018} may explain at least in part. Qualitative examples in addition to \cref{fig:teaser} are in the supplementary material.

As shown in \cref{tab:rivals}, FIXATE demonstrates a PSNR improvement of $0.44$ to $0.70$ dB on the three codecs, for $4\%$ to $9\%$ more bits. ResULIC \cite{DBLP:conf/icml/Ke000ZG025} and Promptus \cite{DBLP:conf/aaai/WuLTHZZ26}, which also adapt the conditioning to each image, do not improve the PSNR of any codec. The rate of their conditioning is absent from the objective (\cref{sec:intro}), and its bits are thus not traded against the distortion. FIXATE also achieves the shortest encoding time on every codec, more than 13 times shorter than ResULIC on StableCodec and RDEIC and more than 180 times shorter than Promptus.

Latent refinement \cite{DBLP:conf/cvpr/CamposMDS19,NEURIPS2020_066f182b} applies the same optimization to the latent $\hat{w}$ of the codec bitstream. Compared to FIXATE, its PSNR gain is $0.29$ to $0.62$ dB lower on StableCodec and DiffC, with LPIPS and DISTS $30.9\%$ to $65.7\%$ above the codec alone. On these two codecs, the conditioning of \cref{sec:cond} is thus a more efficient channel for the bits than $\hat{w}$ alone. Adding FIXATE improves the PSNR and LPIPS of latent refinement on every codec (\cref{tab:variants}). On RDEIC, where latent refinement has the larger gain, and on DiffC, the combination also outperforms FIXATE alone in PSNR. This suggests that, on these codecs, the two channels can encode complementary information.

\begin{figure}[t]
  \centering
  \includegraphics[width=\columnwidth]{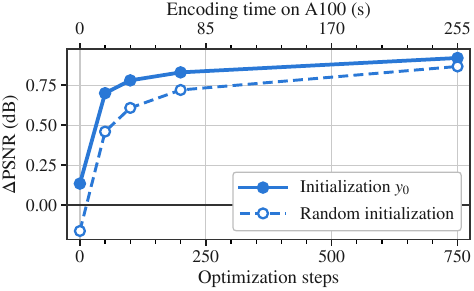}
  \caption{$\Delta$PSNR of FIXATE over StableCodec alone against the number of optimization steps, for initialization at the mode of the entropy model or at random, on Kodak at 0.035 bpp.}
  \label{fig:steps_ablation}
\end{figure}

\subsection{Ablation study}\label{sec:ablation}
\textbf{Compression model.} Fixed quantization in \cref{tab:variants} removes the compression model and its rate term ($\lambda = 0$ in \cref{eq:vector-rd}). The vector then costs $5.5$ to $7.5$ times the codec bitstream, against less than a tenth for FIXATE. At this cost, PSNR remains $0.21$ to $0.64$ dB below FIXATE. The rate term of \cref{sec:vector-coding}, absent from ResULIC and Promptus, thus significantly improves the coding efficiency of the vector.
\\
\textbf{Fine-tuning.} With pre-training only, the PSNR gain is $0.17$ to $0.55$ dB lower and, on RDEIC, PSNR is below that of the codec alone (\cref{tab:variants}). Fine-tuning through the decoder improves PSNR, LPIPS and DISTS on the three codecs without increasing the bitrate or the encoding time. This is consistent with the hypothesis that pre-training alone, whose loss in \cref{eq:vector-pretraining} does not depend on the decoder, is insufficient to minimize the distortion of the decoded image.
\\
\textbf{Initialization and optimization steps.} With the fine-tuned $\theta$, \cref{fig:steps_ablation} compares the mode of the entropy model of \cref{sec:vector-coding} with a random initialization of $y$, from 0 to 750 steps. The $\Delta$PSNR of the mode is above that of random initialization at every number of steps, zero included, and random initialization requires 200 steps, four times the encoding time, to outperform the mode at 50 steps. On StableCodec, initializing at the mode thus reduces the encoding time for a given fidelity. Beyond 50 steps, the PSNR gain per step decreases, so further steps trade encoding time for fidelity.

\subsection{Complexity analysis}\label{sec:complexity}
The encoding complexity of FIXATE arises from optimizing one conditioning vector per image through the frozen decoder, with the compression model and the initialization $y_0$ trained in advance. With 50 optimization steps, the encoding time is 17 to 250 times that of the codec, the shortest among the per-image methods of \cref{tab:rivals} on every codec.

On an A100 GPU, each optimization step takes 0.34, 0.46 and 2.11 s with StableCodec, RDEIC and DiffC, and the supplementary material reports encoding times and memory. The decoder and its denoising steps are unchanged.

\section{Conclusion}\label{sec:conclusion}

In this work, we presented FIXATE, a plug-and-play module that fits a rate-constrained conditioning vector to each image through a frozen diffusion decoder. The learned vector transmits image-specific information about details omitted from the codec bitstream. Without it, those details are determined directly by the generative prior and may be inconsistent with the original image: by guiding their reconstruction, FIXATE improves pixel-level fidelity. Its compression model is codec-agnostic and therefore shared across all the tested codecs.
Across three codecs and four datasets, FIXATE yields BD-PSNR gains of $0.25$ up to $0.60$ dB at equal total bitrate, with gains of $0.32$ up to $1.03$ dB at $0.03$ bpp.

Perceptual quality and realism improve on DiffC and are largely preserved on RDEIC, with a $3$ to $8\%$ loss on StableCodec. 

Compared with ResULIC and Promptus, FIXATE achieves larger fidelity gains, and with $50$ optimization steps it encodes faster than ResULIC, Promptus, and latent refinement. Nevertheless, per-image fitting makes encoding slower than the baseline codec, while leaving the decoder and its computational cost unchanged.

\section*{Acknowledgements}
This work is supported by Hi!\ PARIS and ANR/France 2030 program (\mbox{ANR-23-IACL-0005}). We acknowledge the EuroHPC Joint Undertaking for awarding this project access to the EuroHPC supercomputer Arrhenius, hosted by NAISS at Link\"oping University (Sweden), through a EuroHPC AI Factory for Science and Collaborative EU Projects access call (proposal ID \mbox{EHPC-AIF-2026SC04-336}). This work was also performed using HPC resources from GENCI--IDRIS (Jean Zay).

{
    \small
    \bibliographystyle{ieeenat_fullname}
    \bibliography{supp/supp}
}

\startsupplementary

\suppopencols
\Cref{sec:implementation} provides the hyperparameters, including $\gamma_p$ and $\gamma_s$ of Eq.~(5) and $K_\theta$ of Alg.~1 of the main paper, and \cref{sec:architecture} details the compression model of Sec.~4.3. Then, \cref{sec:encoding} reports the encoding times and memory of Sec.~5.4 of the main paper, and \cref{sec:curves} shows the rate-distortion-perception curves of Fig.~3 on the four datasets. Finally, \cref{sec:qualitative} presents qualitative examples in addition to those of Fig.~1 of the main paper.
       
\section{Hyperparameters}\label{sec:implementation}

\Cref{tab:hparams} reports the hyperparameters, of which the main paper defers $\gamma_p$, $\gamma_s$ and $K_\theta$ to the supplementary material. In Eq.~(5), $\gamma_p$ multiplies the squared error summed over pixels and channels of images in $[-1, 1]$, and $\gamma_s$ multiplies the LPIPS score \cite{zhang2018unreasonable}. These two terms have very different scales. At the start of the optimization, the squared error is on average $2.2 \times 10^{4}$ over the training images, while the LPIPS score is $0.12$. Without weights, the squared error would therefore dominate the objective. To balance the two terms, each one is divided by its mean initial value over the $N$ training images and then multiplied by a relative weight,
\begin{equation}
\ifsupptwocol
\begin{aligned}
\gamma_p &= w_p \Big(\frac{1}{N}\sum_{n=1}^{N} \lVert G(y_n^{(0)}) - x_n \rVert_2^2\Big)^{-1}, \\
\gamma_s &= w_s \Big(\frac{1}{N}\sum_{n=1}^{N} \mathcal{L}_{\mathrm{LPIPS}}\big(G(y_n^{(0)}), x_n\big)\Big)^{-1},
\end{aligned}
\else
\gamma_p = w_p \Big(\frac{1}{N}\sum_{n=1}^{N} \lVert G(y_n^{(0)}) - x_n \rVert_2^2\Big)^{-1}, \qquad
\gamma_s = w_s \Big(\frac{1}{N}\sum_{n=1}^{N} \mathcal{L}_{\mathrm{LPIPS}}\big(G(y_n^{(0)}), x_n\big)\Big)^{-1},
\fi
\label{eq:gamma_weights}
\end{equation}
where $y_n^{(0)}$ is the initial vector of image $x_n$, $w_p = 7$ and $w_s = 3$. With the weights of \cref{eq:gamma_weights}, the squared error and the LPIPS score initially contribute to Eq.~(5) in a ratio of 7 to 3 on average.

\suppclosecols
\begin{table}[H]
  \centering
  \small
  \caption{Hyperparameters of FIXATE, by equation, algorithm or section of the main paper. The number of optimization steps $K_y$ differs between training and encoding. Both compression models share every hyperparameter except $\lambda$.}
  \label{tab:hparams}
  
\begin{tabular}{@{}ccccccc@{}}
\toprule
\multicolumn{2}{c}{Eq.~(5)} & \multicolumn{1}{c}{Eq.~(4)} & \multicolumn{3}{c}{Alg.~1} & \multicolumn{1}{c}{Sec.~5.1} \\
\cmidrule(r){1-2}\cmidrule(lr){3-3}\cmidrule(lr){4-6}\cmidrule(l){7-7}
$\gamma_p$ & $\gamma_s$ & $\lambda$ & $T$ & $K_\theta$ & $K_y$ & $K_y$ \\
\midrule
$3.245\times10^{-4}$ & 24.76 & 0.001 and 0.01 & 4 & 22500 & 2000 & 700 \\
\bottomrule
\end{tabular}

\end{table}

\section{Architecture of the compression model}\label{sec:architecture}
\begin{figure}[H]
  \centering
  \includegraphics[width=0.84\textwidth,height=0.8\textheight,keepaspectratio]{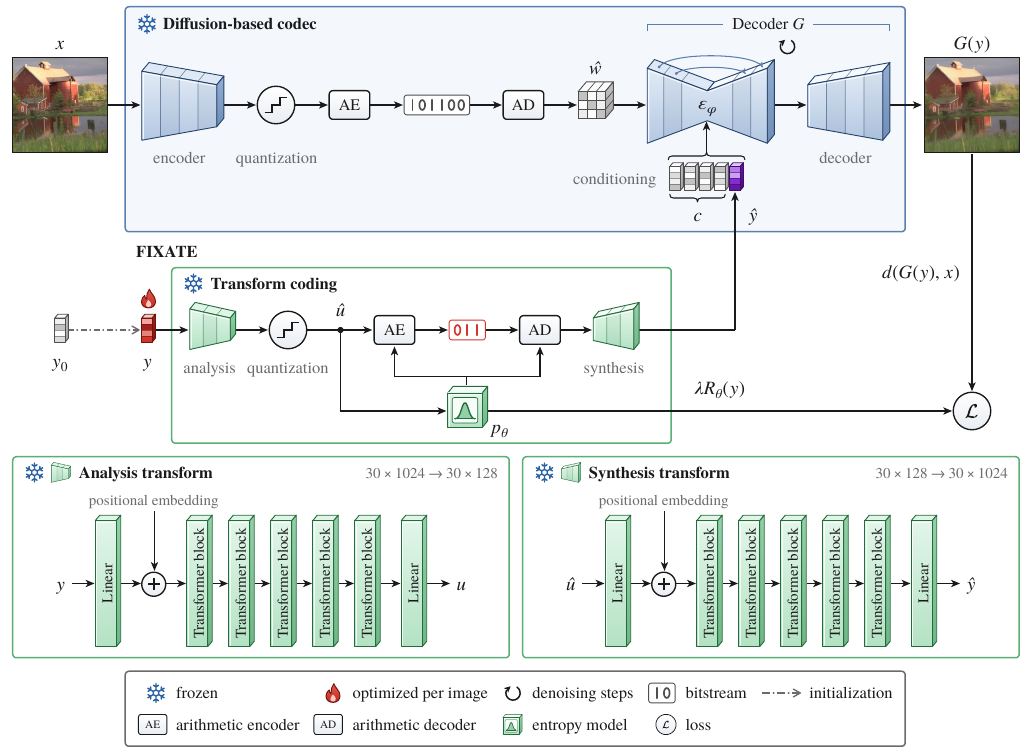}
  \caption{Analysis and synthesis transforms of the compression model. The top panel illustrates the pipeline of Fig.~2 of the main paper, and the bottom panels the layers of the two transforms.}
  \label{fig:arch_framework}
\end{figure}

The conditioning vector $y \in \mathbb{R}^{30\times 1024}$, called a vector for brevity and drawn as one embedding in Fig.~2 of the main paper, comprises 30 token embeddings with the dimension of those of the conditioning $c$. The analysis and synthesis transforms, illustrated in \cref{fig:arch_framework}, each consist of a learned positional embedding and five Transformer blocks \cite{vaswani2017attention} between two linear layers. The two transforms convert $y$ into the latent $u$ of size $30\times 128$ and the quantized latent $\hat{u}$ into the reconstructed vector $\hat{y}$, respectively.

\begin{figure}[H]
  \centering
  \includegraphics[width=0.84\textwidth,height=0.8\textheight,keepaspectratio]{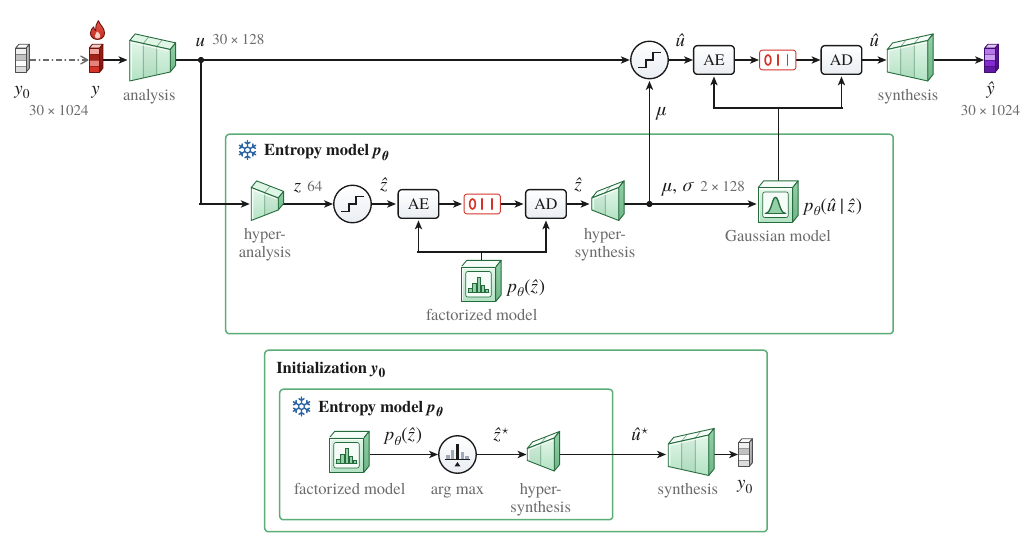}
  \caption{Entropy model $p_\theta$, drawn with input $\hat{u}$ in Fig.~2 of the main paper. Here, the hyper-analysis transform is applied to $u$ before quantization, and $\mu$ is subtracted from $u$ before rounding. Although two bitstreams are drawn, a single bitstream of the vector contains $\hat{z}$ followed by $\hat{u} - \mu$. The bottom panel illustrates the shared initialization $y_0$ of Eq.~(9) of the main paper, where the mode of the entropy model is computed as $\hat{z}^\star = \arg\max_{\hat{z}} p_\theta(\hat{z})$ followed by $\hat{u}^\star = \mu(\hat{z}^\star)$.}
  \label{fig:arch_entropymodel}
\end{figure}

\begin{figure}[H]
  \centering
  \includegraphics[width=0.84\textwidth,height=0.8\textheight,keepaspectratio]{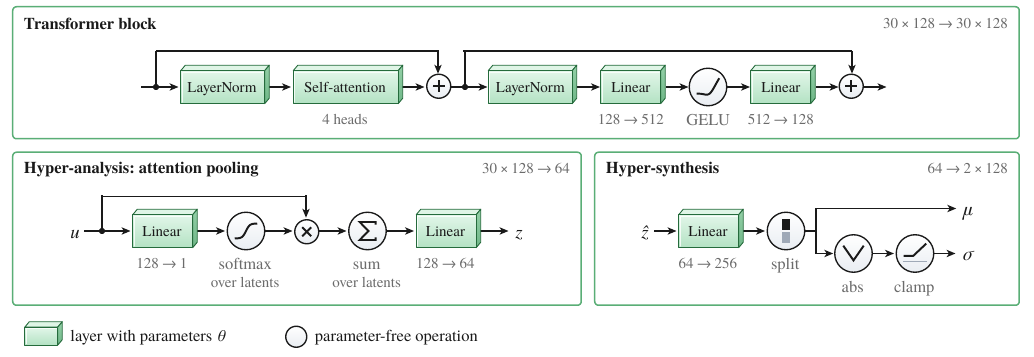}
  \caption{Module structures. The Transformer block of the analysis and synthesis transforms is drawn above the hyper-analysis transform (attention pooling over the 30 rows of $u$, labeled latents) and the hyper-synthesis transform ($\sigma \geq 0.11$). Green boxes denote layers with parameters $\theta$, circles parameter-free operations.}
  \label{fig:arch_modules}
\end{figure}

The entropy model $p_\theta$ (\cref{fig:arch_entropymodel}) is a mean-scale hyperprior \cite{balle2018variational,minnen2018joint}. A hyper-analysis transform, illustrated in \cref{fig:arch_modules}, computes a hyper-latent $z \in \mathbb{R}^{64}$, quantized to $\hat{z}$ and coded with a factorized model $p_\theta(\hat{z})$. From $\hat{z}$, a hyper-synthesis transform predicts the mean $\mu$ and the scale $\sigma$ of a Gaussian model $p_\theta(\hat{u} \mid \hat{z})$, shared by the 30 rows of $u$, with $u$ quantized as $\hat{u} = \mathrm{round}(u - \mu) + \mu$. The rate of Eq.~(3) of the main paper consists of two terms,
\begin{equation}
R_\theta(y) = -\log_2 p_\theta(\hat{u} \mid \hat{z}) - \log_2 p_\theta(\hat{z}).
\label{eq:rate_hyperprior}
\end{equation}
The rate of $\hat{z}$, the second term of \cref{eq:rate_hyperprior}, is part of the objective of Eq.~(4) of the main paper and of the reported bitrates.

The compression model, with two million parameters, operates in the conditioning space of Stable Diffusion 2.1 \cite{rombach2022high}, shared by SD-Turbo \cite{sauer2024adversarial}, StableCodec \cite{zhang2025stablecodec}, RDEIC \cite{li2025rdeic} and DiffC \cite{theis2022lossy,vonderfecht2025lossy}. It is trained once with SD-Turbo as the Stable Diffusion model $G$ of the main paper and used with the three codecs. For a codec built on another conditioning space, the compression model alone would require retraining.

\suppclosecols

\suppclosecols

\suppclosecols

\section{Encoding time and memory}\label{sec:encoding}

As stated in Sec.~5.4 of the main paper, the encoding complexity of FIXATE arises from fitting one conditioning vector per image through the frozen decoder, whose denoising steps are unchanged. \Cref{tab:timing} reports the encoding time and peak GPU memory, between 10.5 and 22.0~GB. The time increases with the number of optimization steps, from 18 to 270~s with StableCodec and from 80 to 1070~s with the multi-step DiffC. Figure 4 of the main paper shows the PSNR improvement on StableCodec up to 750 steps.

\suppclosecols
\begin{table}[H]
  \centering
  \small
  \caption{Encoding time per image of FIXATE at $K_y$ optimization steps, and peak GPU memory, for $512 \times 512$ Kodak crops on an A100 GPU. Times include codec encoding and the optimization steps but exclude model loading. RDEIC $\lambda_{\mathrm{RDEIC}} = 0.25$ and DiffC $T_{\mathrm{DiffC}} = 99$ are the checkpoints closest in bpp to StableCodec ft2.}
  \label{tab:timing}
  
\begin{tabular}{@{}llcrrrrc@{}}
\toprule
 & & Codec alone & \multicolumn{4}{c}{Encoding time on A100 (s)} & Peak GPU \\
\cmidrule(lr){4-7}
Codec & Checkpoint & bpp & $K_y = 50$ & 100 & 200 & 750 & memory (GB) \\
\midrule
StableCodec & ft2 & 0.036 & 18 & 36 & 72 & 270 & 13.6 \\
RDEIC & $\lambda_{\mathrm{RDEIC}} = 0.25$ & 0.044 & 24 & 42 & 84 & 300 & 22.0 \\
DiffC & $T_{\mathrm{DiffC}} = 99$ & 0.044 & 80 & 149 & 287 & 1070 & 10.5 \\
\bottomrule
\end{tabular}

\end{table}

\suppclosecols\clearpage 
\section{Rate-distortion-perception curves}\label{sec:curves}

\suppclosecols
\begin{figure}[H]
  \centering
  \includegraphics[width=\textwidth]{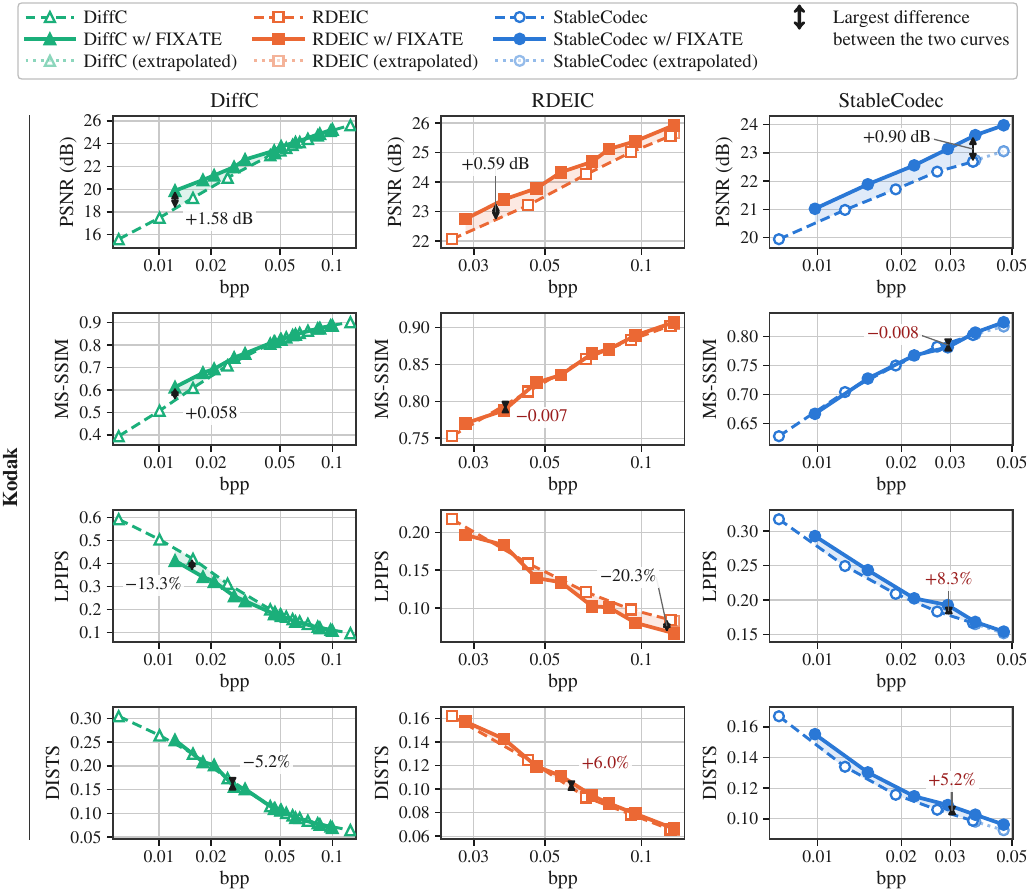}
  \caption{Rate-distortion-perception curves of DiffC, RDEIC and StableCodec with and without FIXATE on Kodak. Rows, from top: PSNR, MS-SSIM, LPIPS and DISTS. Dotted curves extrapolate the codec alone beyond its measured rates. Double arrows mark the largest difference between the two curves.}
  \label{fig:rd_kodak}
\end{figure}

\suppclosecols
\begin{figure}[H]
  \centering
  \includegraphics[width=\textwidth]{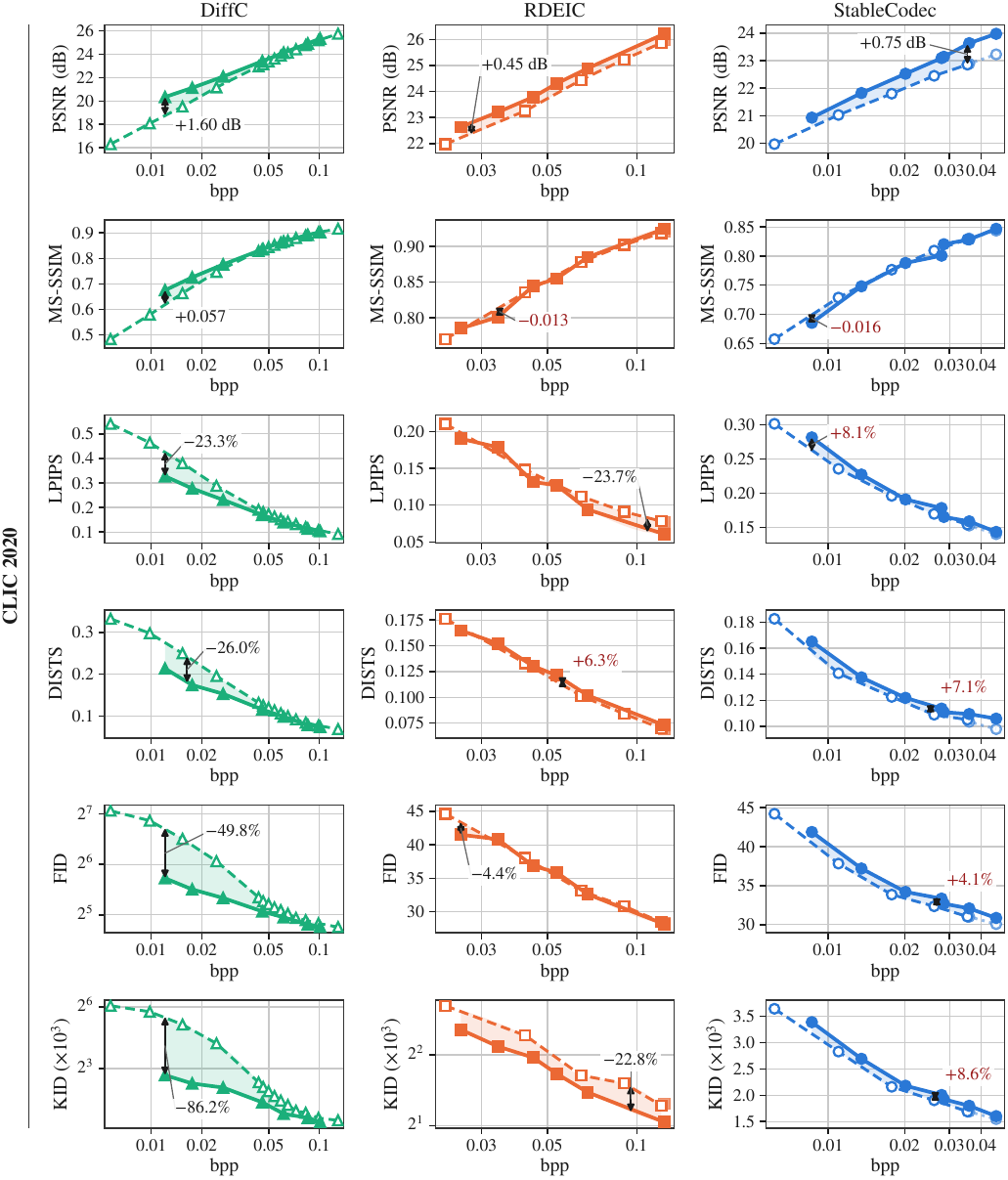}
  \caption{Rate-distortion-perception curves of DiffC, RDEIC and StableCodec with and without FIXATE on CLIC 2020. Rows, from top: PSNR, MS-SSIM, LPIPS, DISTS, FID and KID. Dotted curves extrapolate the codec alone beyond its measured rates. Double arrows mark the largest difference between the two curves. The legend is that of \cref{fig:rd_kodak}.}
  \label{fig:rd_clic2020}
\end{figure}

\suppclosecols
\begin{figure}[H]
  \centering
  \includegraphics[width=\textwidth]{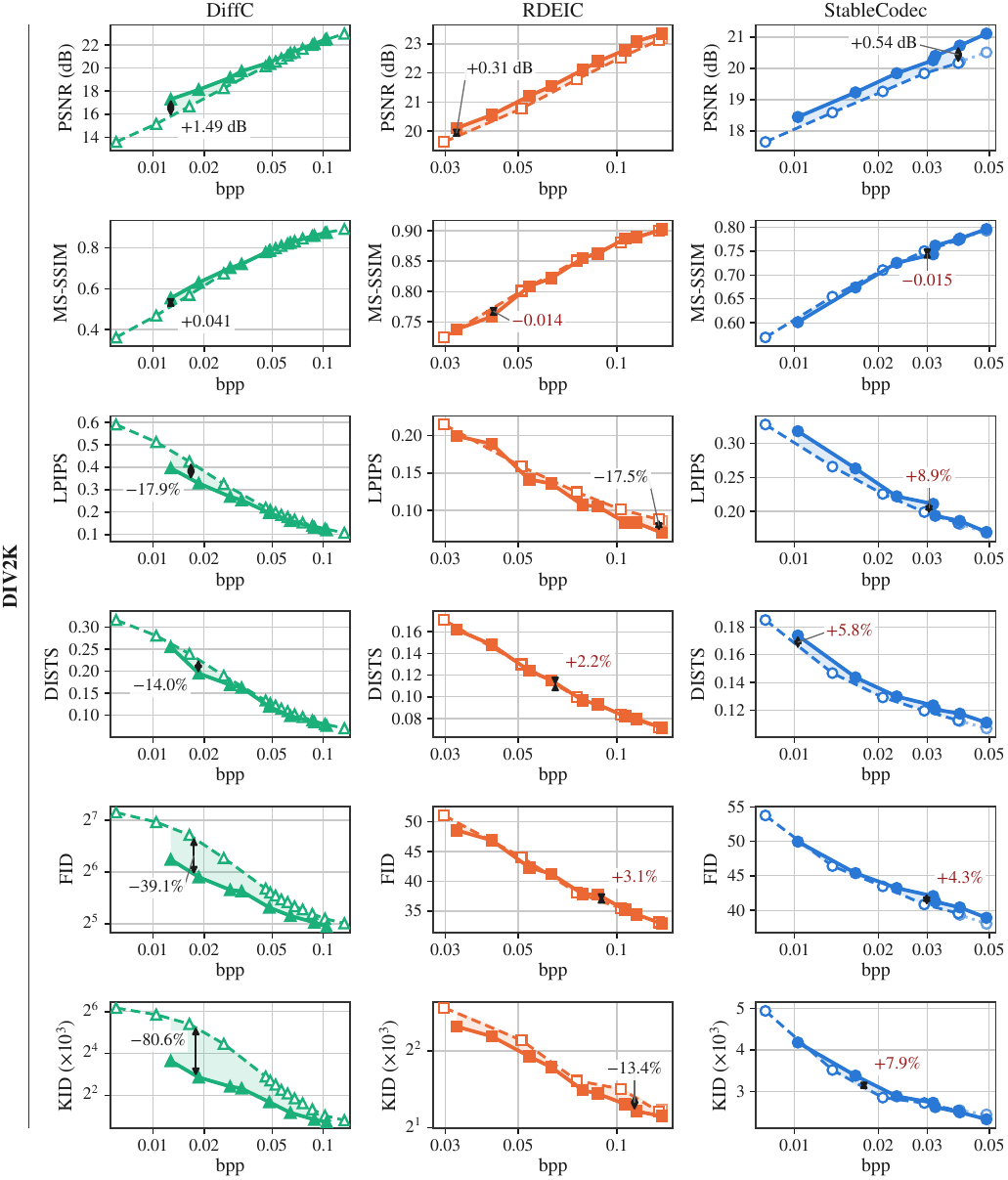}
  \caption{Rate-distortion-perception curves of DiffC, RDEIC and StableCodec with and without FIXATE on DIV2K. Rows, from top: PSNR, MS-SSIM, LPIPS, DISTS, FID and KID. Dotted curves extrapolate the codec alone beyond its measured rates. Double arrows mark the largest difference between the two curves. The legend is that of \cref{fig:rd_kodak}.}
  \label{fig:rd_div2k}
\end{figure}

\suppclosecols
\begin{figure}[H]
  \centering
  \includegraphics[width=\textwidth]{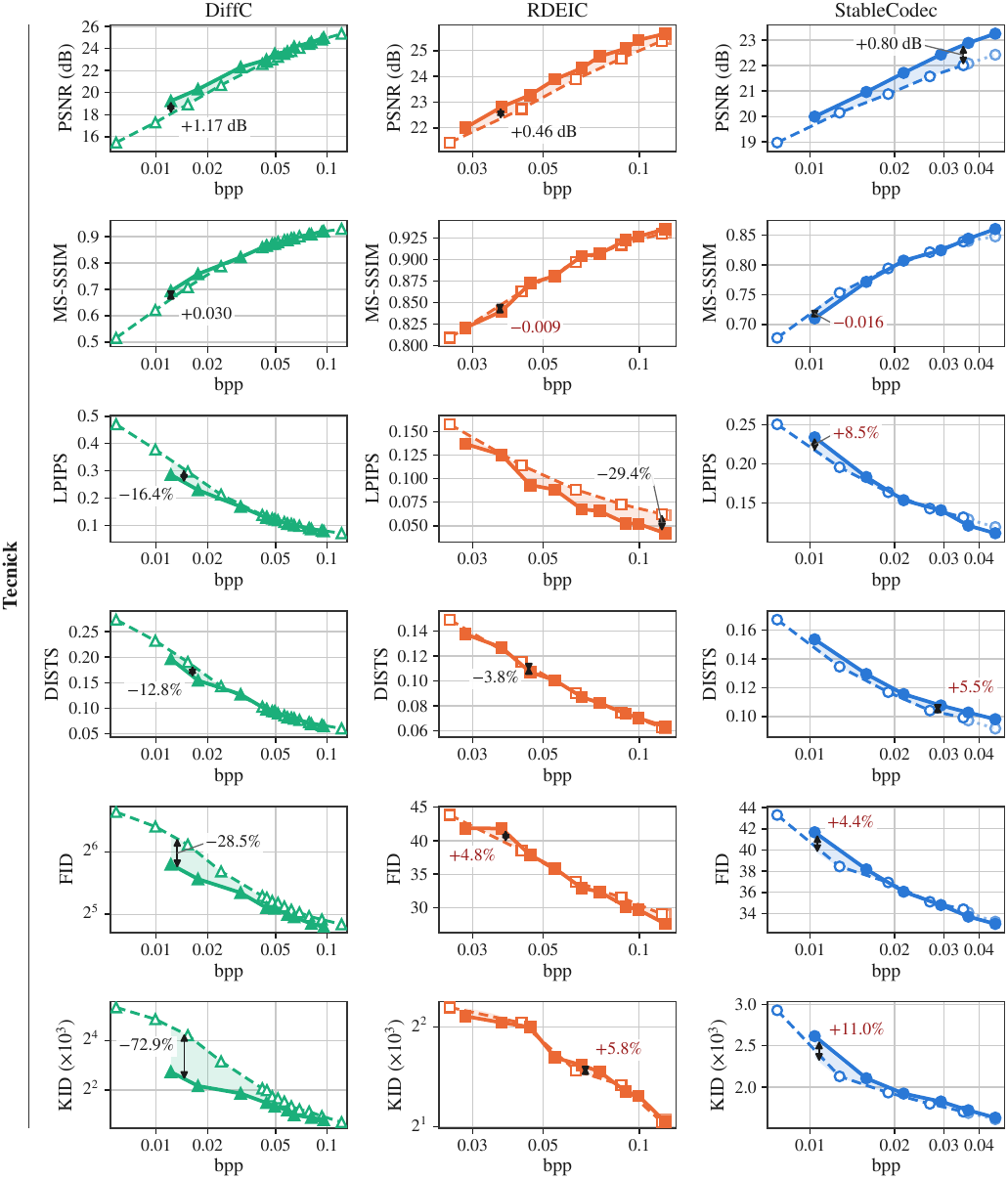}
  \caption{Rate-distortion-perception curves of DiffC, RDEIC and StableCodec with and without FIXATE on Tecnick. Rows, from top: PSNR, MS-SSIM, LPIPS, DISTS, FID and KID. Dotted curves extrapolate the codec alone beyond its measured rates. Double arrows mark the largest difference between the two curves. The legend is that of \cref{fig:rd_kodak}.}
  \label{fig:rd_tecnick}
\end{figure}

\section{Qualitative examples}\label{sec:qualitative}

\begin{figure}[H]
  \centering
  \includegraphics[width=\textwidth]{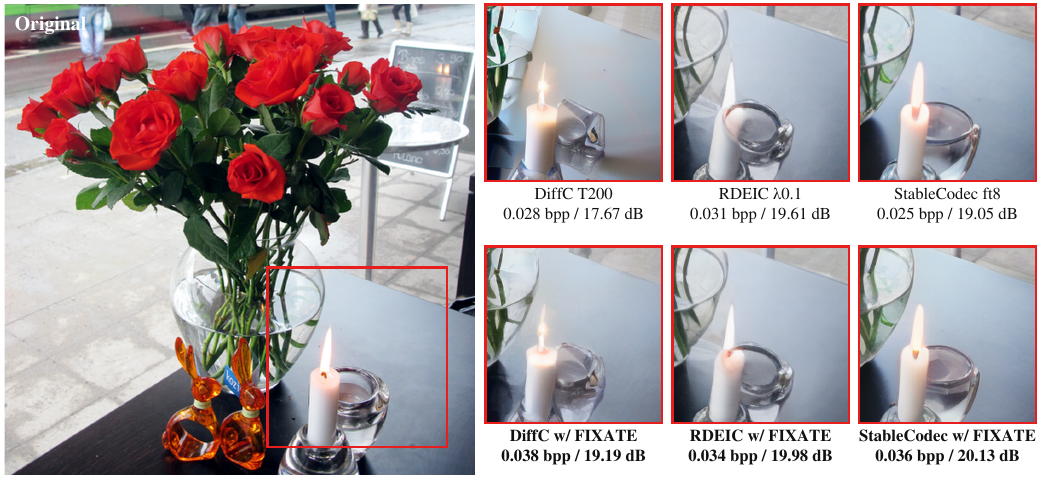}
  \caption{Tecnick image 029. StableCodec alone omits the wick, and RDEIC alone merges candle and flame into one cone. With FIXATE, the wick is visible and the flame is separate.}
  \label{fig:qual_01}
\end{figure}

\begin{figure}[H]
  \centering
  \includegraphics[width=\textwidth]{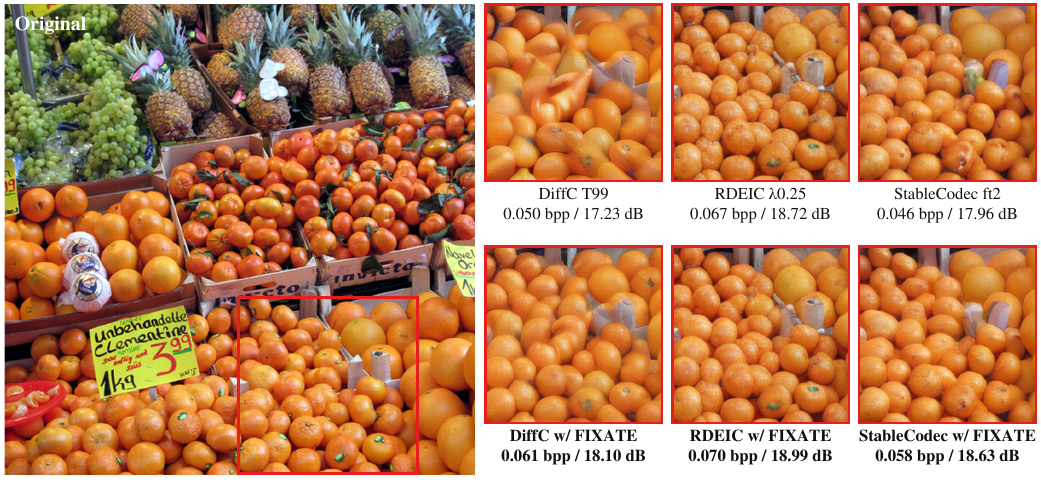}
  \caption{Tecnick image 030. Among the round fruits, DiffC alone generates a pointed, elongated one, absent from the original and from the crop with FIXATE.}
  \label{fig:qual_02}
\end{figure}

\begin{figure}[H]
  \centering
  \includegraphics[width=\textwidth]{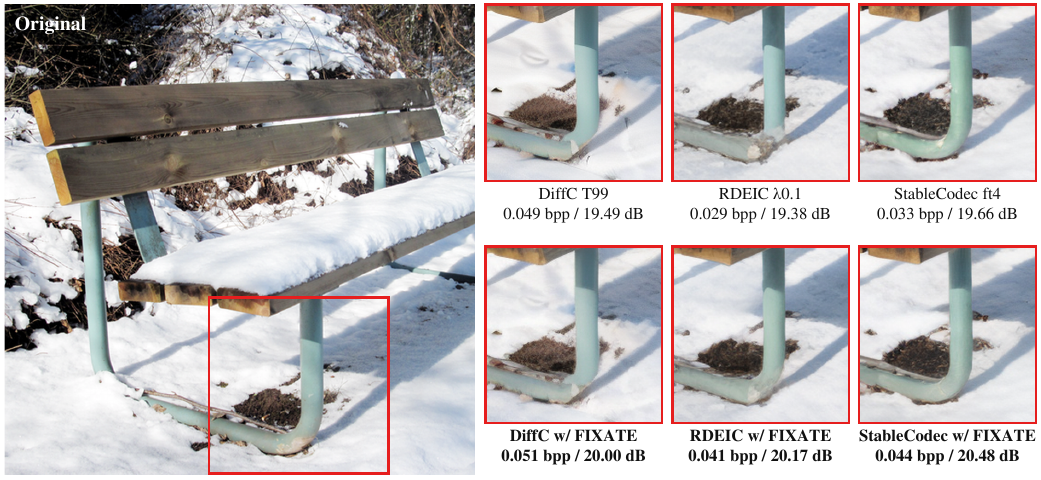}
  \caption{Tecnick image 027. The bent leg of the bench is interrupted at the bend with RDEIC alone and unbroken with FIXATE, as in the original.}
  \label{fig:qual_03}
\end{figure}

\begin{figure}[H]
  \centering
  \includegraphics[width=\textwidth]{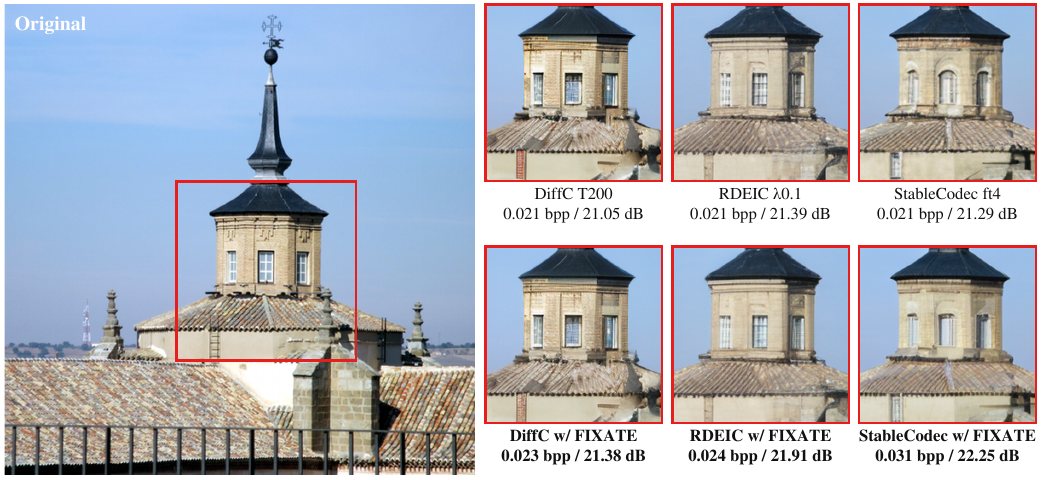}
  \caption{Tecnick image 013. The three windows of the drum, rectangular in the original, are arched with StableCodec alone and partly rectangular with FIXATE.}
  \label{fig:qual_04}
\end{figure}

\begin{figure}[H]
  \centering
  \includegraphics[width=\textwidth]{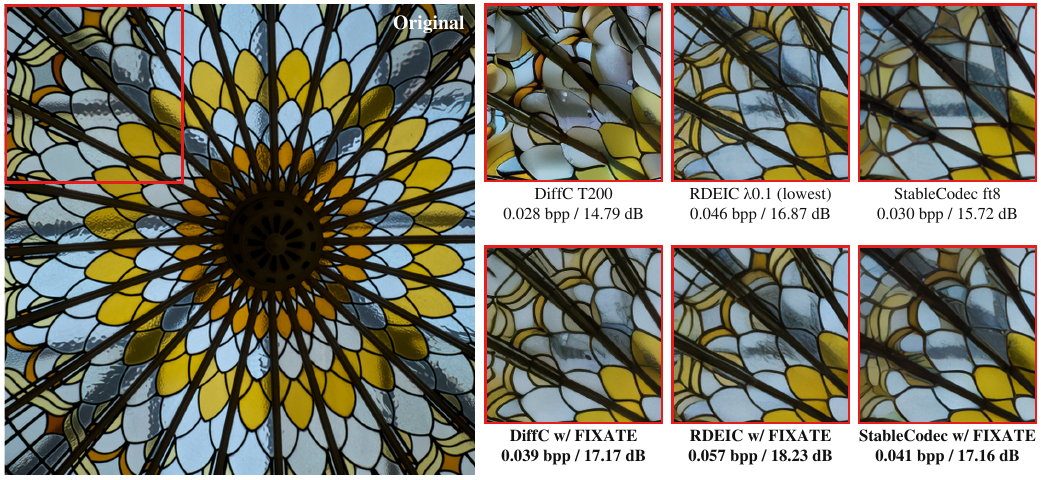}
  \caption{DIV2K image 0821. The three codecs alone render the panes of the leaded glass with angular outlines, and DiffC alone renders them as irregular shapes in relief. With FIXATE, the panes are flat and their outlines are closer to the original.}
  \label{fig:qual_05}
\end{figure}

\begin{figure}[H]
  \centering
  \includegraphics[width=\textwidth]{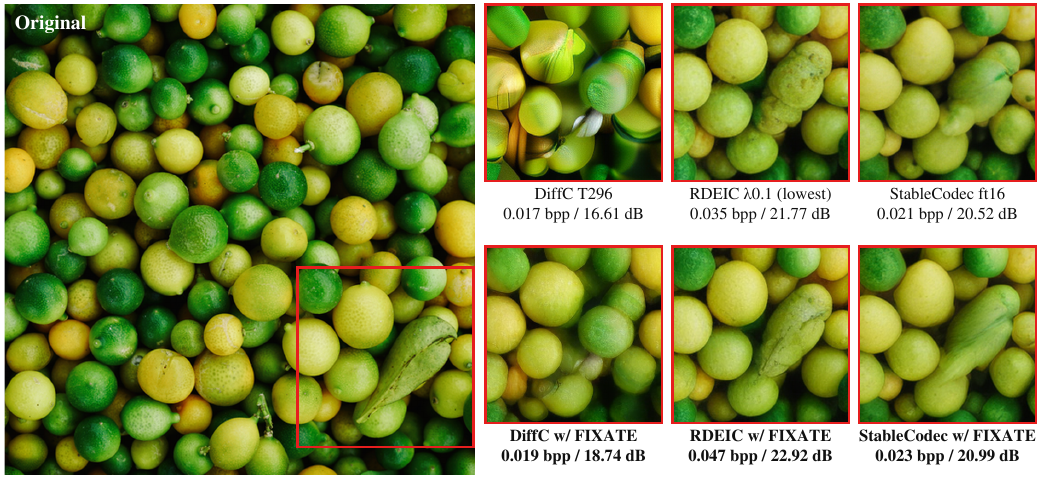}
  \caption{DIV2K image 0802. The leaf has a rounded, irregular outline with StableCodec or RDEIC alone and an elongated one with FIXATE. The limes, angular with DiffC alone, are round with FIXATE.}
  \label{fig:qual_06}
\end{figure}

\begin{figure}[H]
  \centering
  \includegraphics[width=\textwidth]{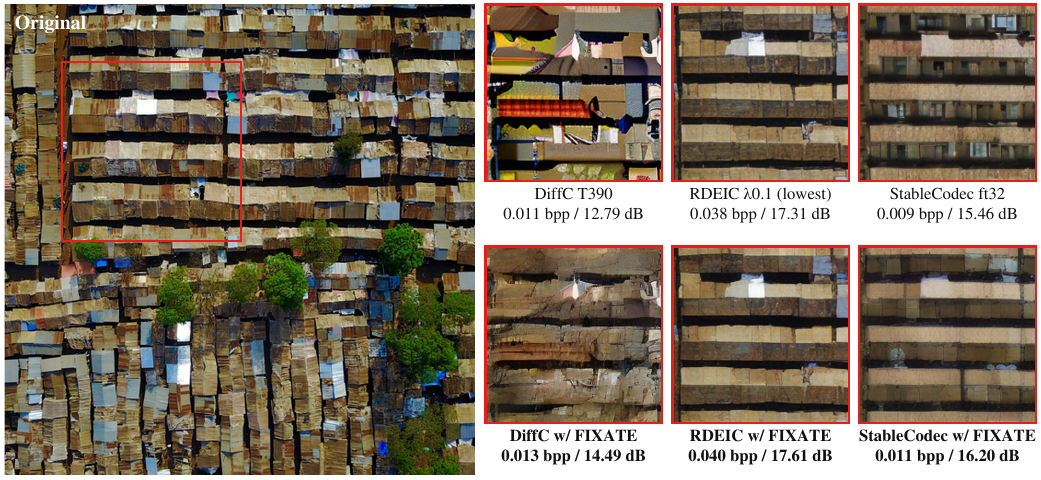}
  \caption{DIV2K image 0875. With FIXATE, StableCodec preserves the rows of roofs, which the codec alone reconstructs as a facade with windows, absent from the original.}
  \label{fig:qual_07}
\end{figure}

\begin{figure}[H]
  \centering
  \includegraphics[width=\textwidth]{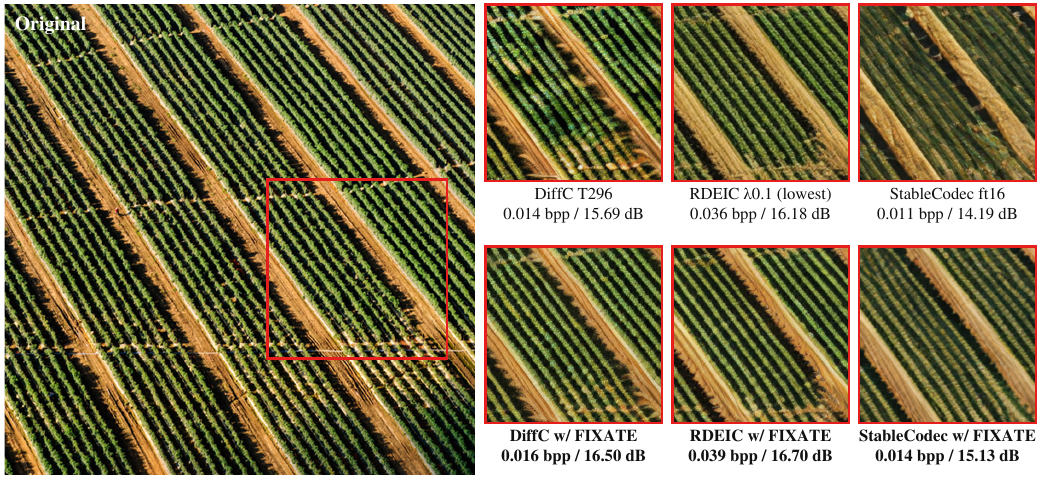}
  \caption{DIV2K image 0897. With StableCodec alone, the dirt tracks between the rows of plants have a rope-like texture. With FIXATE, this texture is absent, as in the original.}
  \label{fig:qual_08}
\end{figure}

\begin{figure}[H]
  \centering
  \includegraphics[width=\textwidth]{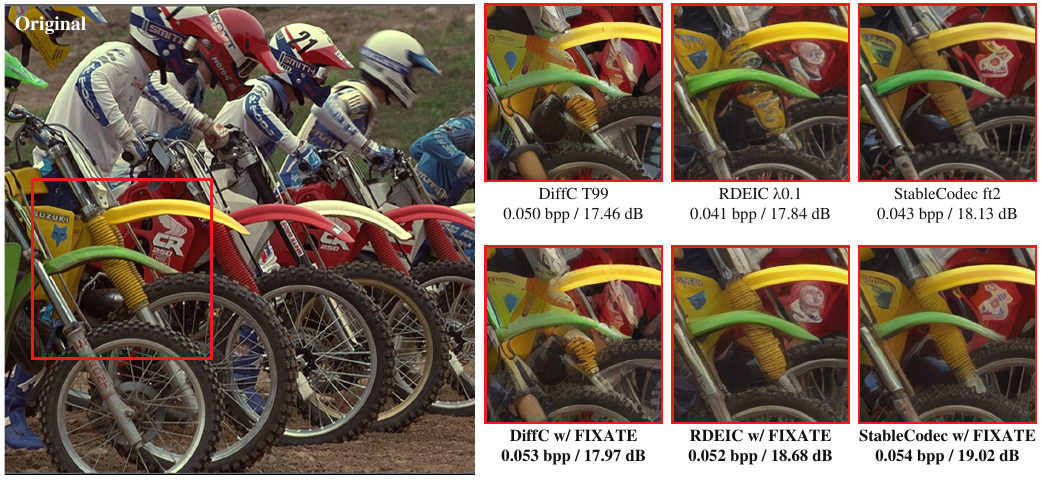}
  \caption{Kodak image 05. FIXATE recovers the ribbed yellow fork boot of the motorcycle, which RDEIC alone reconstructs as an irregular shape without ribs.}
  \label{fig:qual_09}
\end{figure}

\begin{figure}[H]
  \centering
  \includegraphics[width=\textwidth]{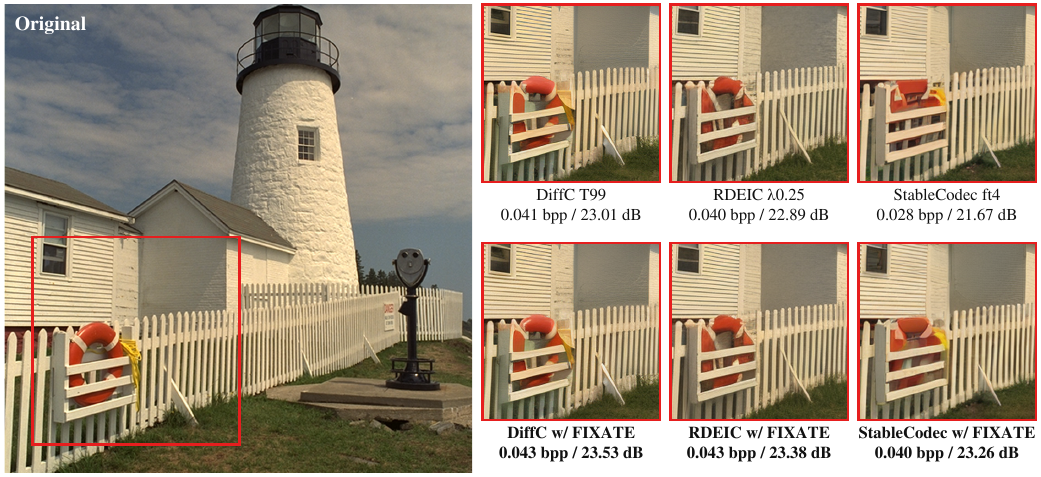}
  \caption{Kodak image 19. With FIXATE, the life ring on the fence is round, with white straps, closer to the original. StableCodec alone renders it as a red rectangle.}
  \label{fig:qual_10}
\end{figure}

\begin{figure}[H]
  \centering
  \includegraphics[width=\textwidth]{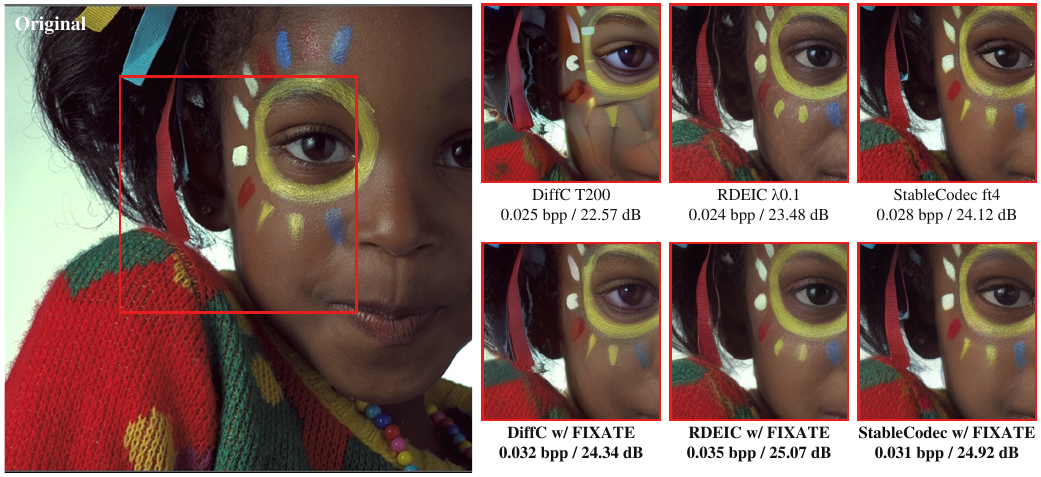}
  \caption{Kodak image 15. DiffC alone reconstructs the cheek as angular facets and omits the blue paint stroke. With FIXATE, the cheek is continuous, with its blue stroke. With RDEIC alone, the skin has a creased texture, which is absent with FIXATE.}
  \label{fig:qual_11}
\end{figure}

\begin{figure}[H]
  \centering
  \includegraphics[width=\textwidth]{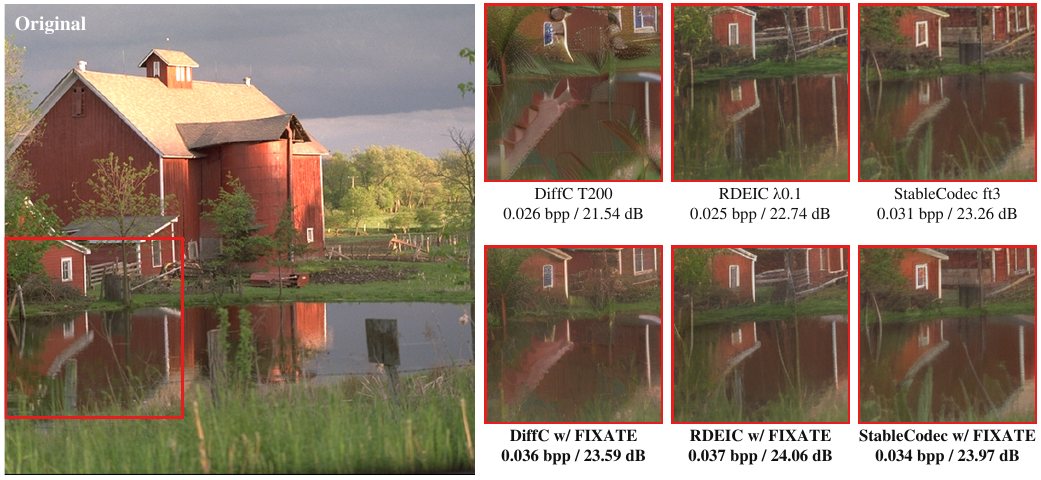}
  \caption{Kodak image 22. In the reflection on the pond, DiffC alone introduces a pink fan-like shape. With FIXATE, the reflection is closer to the original.}
  \label{fig:qual_12}
\end{figure}

Given the variety of the test images, \crefrange{fig:qual_01}{fig:qual_12} show four examples for each of Tecnick, DIV2K validation and Kodak, in addition to Fig.~1 of the main paper. As in that figure, the red-box crops of each codec alone (top) are compared to those with FIXATE (bottom) at the same checkpoint. The labels indicate the total bitrate, including the bits of FIXATE, and the PSNR of the whole image, while ``(lowest)'' marks the lowest-bitrate checkpoint of a codec that has none at a comparable bitrate. FIXATE reduces detail inconsistent with the original, such as the facade of \cref{fig:qual_07} and the rectangular life ring of \cref{fig:qual_10}, although some crops change little.

\suppclosecols

\suppclosecols

\suppclosecols

\suppclosecols

\suppclosecols

\suppclosecols

\suppclosecols

\suppclosecols

\suppclosecols

\suppclosecols

\suppclosecols

\suppclosecols

\suppclosecols

\end{document}